\documentclass[letterpaper,11pt]{article}
\usepackage[margin=1in]{geometry}
\usepackage[utf8]{inputenc}
\usepackage[T1]{fontenc}
\usepackage[numbers]{natbib}
\usepackage{graphicx}
\usepackage{hyperref}
\hypersetup{colorlinks=true,citecolor=red,linkcolor=blue,urlcolor=blue,bookmarksnumbered=true,bookmarksopen=true}
\usepackage{url}
\usepackage{booktabs}
\usepackage{amsfonts}
\usepackage{amsmath}
\usepackage{amssymb}
\usepackage{amsthm}
\usepackage{mathtools}
\usepackage{bm}
\usepackage{nicefrac}
\usepackage{microtype}
\usepackage{xcolor}
\usepackage{algorithm}
\usepackage{algpseudocode}
\usepackage{enumitem}
\newtheorem{theorem}{Theorem}
\newtheorem{lemma}[theorem]{Lemma}
\newtheorem{corollary}[theorem]{Corollary}
\newtheorem{proposition}[theorem]{Proposition}

\newcommand{\R}{\mathbb{R}}
\newcommand{\E}{\mathbb{E}}
\newcommand{\Var}{\operatorname{Var}}

\newcommand{\dpi}{d^{\pi_\theta}_{\rho}}
\newcommand{\pitheta}{\pi_\theta}
\newcommand{\Qpi}{Q^{\pi_\theta}}
\newcommand{\Vpi}{V^{\pi_\theta}}

\newcommand{\Ltil}{\widetilde{L}}

\newcommand{\eps}{\varepsilon}

\title{Variance-Reduced Post-Training via Action-Level Behavior Policy Optimization\thanks{An earlier version of this paper was accepted for presentation at NeurIPS 2026 \url{https://neurips.cc/virtual/2026/poster/153538}.}}

\author{%
  Jingkai Huang\thanks{New York University. Emails: \href{mailto:jh9959@nyu.edu}{\texttt{jh9959@nyu.edu}} (Jingkai Huang), \href{mailto:zzhou@stern.nyu.edu}{\texttt{zzhou@stern.nyu.edu}} (Zhengyuan Zhou).}\quad
  Berkin Cilingiroglu\thanks{Arena Physica. Emails: \href{mailto:berkin@arena-ai.com}{\texttt{berkin@arena-ai.com}} (Berkin Cilingiroglu), \href{mailto:tommaso.dreossi@arena-ai.com}{\texttt{tommaso.dreossi@arena-ai.com}} (Tommaso Dreossi).}\quad
  Tommaso Dreossi\footnotemark[3]\\[0.5em]
  Qinxun Bai\thanks{Isara Laboratories. Email: \href{mailto:jerry@isara.io}{\texttt{jerry@isara.io}}.}\quad
  Zhengyuan Zhou\textsuperscript{\textdagger,\textdaggerdbl}
}
\date{}
\hypersetup{
  pdftitle={Variance-Reduced Post-Training via Action-Level Behavior Policy Optimization},
  pdfauthor={Jingkai Huang, Berkin Cilingiroglu, Tommaso Dreossi, Qinxun Bai, Zhengyuan Zhou}
}

\begin{document}
\maketitle

\begin{abstract}
Policy gradient methods may suffer from high variance, which limits their sample efficiency. Existing variance-reduction techniques largely focus on estimator design under a fixed sampling policy. In contrast, we ask whether the action-sampling distribution itself, often left at the on-policy default, can be optimized to reduce policy gradient variance. We show that this default is in fact not variance-optimal even when the state distribution is held on-policy. To exploit this, we introduce \emph{Action-Level Behavior Policy Optimization} (AL-BPO), a framework that treats the behavior policy as an action-level proposal distribution at each on-policy state, while keeping the state distribution itself on-policy. For a one-step importance-sampled policy gradient estimator, we sharply decompose its variance into an irreducible state term and a controllable action term, and show that the latter can be minimized in closed form via AL-BPO. Under exact critic and sampling oracles, this yields a strictly tighter nonconvex SGD bound than on-policy sampling whenever the score-weighted critic is action-dependent. We then extend the analysis to approximate critics and parametrized behavior policies updated by a single stochastic step, and verify the resulting sample-efficiency gains empirically. These results identify AL-BPO as a principled mechanism for improving the sample efficiency of policy gradient methods. We also apply AL-BPO to post-train Qwen3-4B-Instruct for one-shot radio-frequency (RF) antenna design using Arena Physica's EM foundation model as a physics reward verifier. 
\end{abstract}

\section{Introduction}
\label{sec:intro}

Policy gradient (PG) methods \citep{williams1992simple,sutton1999policygradient} are widely used in reinforcement learning, and their sample efficiency is largely determined by the variance of the stochastic gradient estimator. A natural and widely studied choice is to estimate the gradient by sampling actions on-policy from the target policy $\pitheta$, but the resulting estimator, while unbiased, can have a large variance and thus produces noisy actor updates that lead to slow convergence. The cause is a \emph{sampling-frequency mismatch}: on-policy sampling weights actions by the policy's visit frequency rather than by their gradient contribution, leaving the highest-signal actions systematically undersampled.

Most existing variance reduction techniques accept this on-policy sampling distribution as the default and improve the estimator through subtracting baselines, replacing returns with advantage estimates, blending TD bootstraps via generalized advantage estimation, or constructing control variates. However, the action sampling distribution itself remains underexplored.

When actions are instead drawn from a behavior policy $\mu$ and corrected by importance sampling (IS), the choice of $\mu$ directly determines the variance of the resulting gradient. The classical off-policy PG literature \citep{precup2000eligibility,degris2012offpolicyac,liu2019statecorrection} treats $\mu$ as given, typically a logger or a heuristic exploration wrapper around $\pitheta$, and does not focus on optimizing $\mu$ itself. Two recent works move toward optimizing $\mu$, but each in a direction different from ours. \citet{hanna2024bps} optimize $\mu$ for off-policy evaluation, targeting the mean squared error of a value estimator rather than the variance of the policy gradient. \citet{papini2024activeis} target the policy gradient directly and study the question at the \textit{trajectory level}: they collect whole rollouts under $\mu$, derive a trajectory optimum behavior, which is generally not realizable and has to be fitted through cross-entropy projection rather than evaluated in closed form.

In this paper we approach the goal of variance reduction for PG from a different angle: Rather than collecting full trajectories from $\mu$ and correcting the induced trajectory distribution shift through trajectory-level IS, we obtain on-policy state samples through a geometric stopping rollout under $\pitheta$ \citep{kakade2003sample,metelli2023discounted} and then take a single off-policy action query at the returned state. This setup uses two standard primitives in actor-critic analysis: a resettable simulator that can be advanced under $\pitheta$ \citep{kakade2003sample} and a critic oracle that can be queried at the returned state. In exchange, $\mu$ never enters the transition kernel, the importance ratio does not accumulate over horizon, and the total variance of the resulting one-step estimator decomposes into a state term invariant to $\mu$ and an action term that $\mu$ alone controls. The result is a separable per-state BPO problem with structurally smaller variance than the trajectory-level construction.

Within this setting the per-state optimum is a closed-form distribution on the action space alone, expressed in the score and the critic that any actor-critic algorithm already maintains, in contrast to the trajectory-space optimum that requires cross-entropy projection. The variance gap against on-policy sampling can now be given by an exact per-state formula that makes precise both when AL-BPO helps and how much. Under exact critic and sampling oracles, this gap plugs into the standard nonconvex SGD analysis and yields a strictly tighter convergence bound than on-policy sampling whenever the score-weighted critic is action-dependent. Conceptually, AL-BPO supplies a new lever for PG variance reduction, distinct from estimator-side techniques and trajectory-level active IS, and implies the on-policy default provably suboptimal even when the state distribution is held on-policy. Further, when the critic is approximate and the behavior policy is restricted to a parametric family, the resulting convergence bound separates the critic bias and the behavior-side error. We complement these theoretical results with experiments on synthetic environments confirming the predicted variance and sample-efficiency gains over standard on-policy PG baselines.

\paragraph{Contributions} Our contributions form a three-step arc: strictly improved action-level variance, leading to a tighter convergence bound than default on-policy PG, delivered by a practical single-step algorithm with theoretical guarantees and empirical validation. We also apply AL-BPO to post-train Qwen3-4B-Instruct for one-shot radio-frequency (RF) antenna design using Arena Physica's EM foundation model as a physics reward verifier. \footnote{Additional implementation details and results omitted from the main text due to space constraints are available at \url{https://www.arenaphysica.com/publications/one-shot-antenna-design}.}

\noindent \textbf{(1) Closed-form AL-BPO.} For every state $s$, the conditional second moment of the one-step importance-sampled PG estimator is minimized by $\mu^{\star}(a\mid s)\propto\pitheta(a\mid s)\sqrt{\psi(s,a)}$ with $\psi(s,a):=\|\nabla_\theta\log\pitheta(a\mid s)\|^2\Qpi(s,a)^2$ (Lemma~\ref{lem:bpo}). The per-state gap against on-policy sampling makes precise both \emph{when AL-BPO helps and how much}: the gain over on-policy sampling grows with the dispersion of $\sqrt{\psi(s,a)}$ across actions.

\noindent \textbf{(2) Exact-oracle convergence with strictly improved variance.} Under exact observation oracles, AL-BPO plugs into the standard nonconvex SGD analysis and \emph{strictly tightens its variance constant} whenever the score-weighted critic is action-dependent (Theorem~\ref{thm:conv-exact} and Corollary~\ref{cor:gap}).

\noindent \textbf{(3) Practical algorithm and approximate-oracle convergence.} A single stochastic step on a parametric $\mu_\beta$ gives an implementable AL-BPO actor-critic (Algorithm~\ref{alg:practical-bpo}). Its convergence bound (Theorem~\ref{thm:conv-approx}) decomposes into a critic-induced bias that is independent of $\mu$, a behavior-side variance term, and a tracking error against the stage-wise optimum behavior policy (Proposition~\ref{prop:track}).

The rest of the paper is organized as follows. Section~\ref{sec:setup} provides the model setup. Section~\ref{sec:bpo} derives the optimal behavior policy. Sections~\ref{sec:exact} and \ref{sec:approx} give convergence guarantees under exact and approximate oracles. Section~\ref{sec:exp} presents experiments on synthetic environments and LLM post-training, and Section~\ref{sec:conclusion} discusses limitations and open directions. Appendices~\ref{sec:related} and~\ref{app:proofs} contain related work and proofs; Appendix~\ref{app:alg-extensions} presents practical AL-BPO implementations, and Appendices~\ref{app:exp} and~\ref{app:rf} provide details of the synthetic and continuous-control experiments and the LLM post-training experiments.

\section{Model Setup}
\label{sec:setup}

We work with a discounted MDP $\mathcal{M}=(\mathcal{S},\mathcal{A},\mathbb{P},r,\gamma)$ with general state space $\mathcal{S}$, action space $\mathcal{A}$, transition kernel $\mathbb{P}$, bounded reward $|r|\le r_{\max}$ and discount factor $\gamma\in (0,1)$. The target policy $\pitheta(a\mid s)$ is parameterized by $\theta\in\R^d$. For a policy $\pi_\theta$, the state-value function $\Vpi$ and action-value function $\Qpi$ are
$$
\Vpi(s) \;:=\; \mathbb{E}^{\pitheta}\!\left[\sum_{t=0}^{\infty} \gamma^{t}\cdot r(s_t, a_t) \;\Big|\; s_0 = s\right], \quad \Qpi(s, a) \;:=\; r(s, a) + \gamma\, \mathbb{E}_{s' \sim \mathbb{P}(\cdot \mid s, a)}\!\left[\Vpi(s')\right],
$$
where the expectation $\mathbb{E}^{\pi_\theta}$ is taken over the trajectory generated by $a_t \sim \pi_\theta(\cdot \mid s_t)$ and $s_{t+1} \sim \mathbb{P}(\cdot \mid s_t, a_t)$. Fix an initial-state distribution $\rho \in \Delta(\mathcal{S})$, the policy-optimization objective is $J(\theta):=\E_{s_0\sim\rho}[\Vpi(s_0)]$ and we denote $J^\star:= \sup_\theta J(\theta)$. The discounted state visitation distribution is 
$$
\dpi(s):=(1-\gamma)\sum_{t=0}^{\infty}\gamma^t \cdot \mathbb{P}(s_t=s\mid s_0\sim\rho,\pitheta),
$$
The policy gradient (PG) theorem \citep{sutton1999policygradient} gives
\begin{equation}
\nabla_\theta J(\theta)
=\dfrac{1}{1-\gamma}\E_{s\sim\dpi}\!\left[\int_\mathcal{A}
\pitheta(a\mid s)\nabla_\theta\log\pitheta(a\mid s)\,\Qpi(s,a)\,\mathrm{d}a\right].
\label{eq:pg}
\end{equation}

\paragraph{Observation model}
The learner interacts with a resettable simulator augmented with local oracles on visited states.
\textbf{(O1) Restart:} draw $s_0\sim\rho$ at any time.
\textbf{(O2) On-policy forward simulation:} at any visited state $s$ and any parameter $\theta$,
draw the environment action $a^{\mathrm{env}}\sim\pi_\theta(\cdot\mid s)$ and query $s'\sim \mathbb{P}(\cdot\mid s,a^{\mathrm{env}})$.
\textbf{(O3) Local critic oracle:} at any parameter $\theta$ and any visited state $s$,
evaluate $Q^{\pi_\theta}(s,a)$ for any queried action $a \in \mathcal A$.
\textbf{(O4) Local behavior oracle:} at any visited state $s$, draw one policy-gradient action $a^{\mathrm{pg}}\sim \mu(\cdot\mid s)$ for policy gradient estimator.

Together, \textbf{(O1)}--\textbf{(O2)} support a geometric-stopping rollout that returns a sample
$\tilde s\sim d_\rho^{\pi_\theta}$ through:
draw $s_0\sim\rho$, repeatedly stop with probability $1-\gamma$, and otherwise advance under $\pitheta$.
This requires $O((1-\gamma)^{-1})$ simulator steps in expectation. 

The reason for restricting $\mu$ to a single action query at the returned state, rather than letting $\mu$ drive the entire rollout as in standard fully off-policy data collection, is to keep the state distribution exactly $d_\rho^{\pi_\theta}$. If $\mu$ were used to advance the simulator, the induced rollout state distribution would deviate from $d_\rho^{\pi_\theta}$, and the resulting policy gradient estimator would suffer from a state-distribution mismatch whose unbiased correction requires the discounted state-density ratio $d_\rho^{\pi_\theta}/d_\rho^{\mu}$, an object that is generally unknown and notoriously hard to estimate \citep{zhang2022breaking}. Carrying such a correction through the analysis would entangle the variance contribution of $\mu$ with the bias and variance of the density-ratio estimator and obscure the action-level variance benefit of AL-BPO. The current observation model isolates this effect by absorbing the state distribution shift into the rollout, which is standard in the PG sample complexity literature \citep{kakade2003sample,metelli2023discounted} for theoretical analysis.

Besides, we note that the rollout actions $a_t^{\mathrm{env}}$ are used only to generate the returned state sample $\tilde s$ and are not reused for policy-gradient estimation. By contrast, the action $a^{\mathrm{pg}}$ sampled in \textbf{(O4)} is used only for constructing the importance-sampled policy-gradient estimator at the returned state and does not affect the state transition. In Section \ref{sec:approx}, \textbf{(O3)} will be weakened to an $\xi$-approximate critic oracle and \textbf{(O4)} will be replaced by a parametrized behavior oracle.

\paragraph{Assumptions}
Throughout, we impose the following standard regularity conditions. \textbf{(A1) Coverage:} every behavior policy $\mu$ used by the algorithm and every $(s,a)$,
$\pi_\theta(a\mid s)>0$ implies $\mu(a\mid s)>0$. \textbf{(A2) Score bound:} there exists a constant $G<\infty$ such that $\|\nabla_\theta\log\pitheta(a\mid s)\|_2\le G$ for all $(\theta,s,a)$. \textbf{(A3) Smoothness:} the objective $J(\theta)$ is $\Ltil$-smooth for some constant $\Ltil < \infty$. 

Assumptions \textbf{(A1)}--\textbf{(A3)} are standard in IS-based off-policy policy gradient analysis and ensure that the estimator is well-defined and the optimization landscape is regular enough for nonconvex SGD arguments.

\section{Variance Reduction via Behavior Policy Optimization}
\label{sec:bpo}

\paragraph{Policy gradient estimator}

Given state $\tilde{s}\sim d_\rho^{\pi_\theta}$, we construct the one-step IS gradient estimator
\begin{equation}
\hat{g}(\tilde{s},a^{\mathrm{pg}})\;:=\;\dfrac{1}{1-\gamma}\cdot
\frac{\pitheta(a^{\mathrm{pg}}\mid \tilde{s})}{\mu(a^{\mathrm{pg}}\mid \tilde{s})}\cdot
\nabla_\theta\log\pitheta(a^{\mathrm{pg}}\mid \tilde{s})\cdot\Qpi(\tilde{s},a^{\mathrm{pg}}),
\qquad a^{\mathrm{pg}}\sim\mu(\cdot\mid \tilde{s}).
\label{eq:est}
\end{equation}
This estimator is action-only off-policy: the state distribution is on-policy and needs no correction. For any fixed $s$,
\begin{align}\label{change_measure}
\E_{a\sim\mu}[\hat g(s,a)\mid s]
=
\dfrac{1}{1-\gamma}
\E_{a\sim\pi_\theta}
\left[
\nabla_\theta \log \pi_\theta(a\mid s)\, Q^{\pi_\theta}(s,a)
\right].  
\end{align}
Taking expectation over $\tilde s\sim d_\rho^{\pi_\theta}$ in (\ref{eq:est}) recovers the (exact) policy gradient in~\eqref{eq:pg}.

\paragraph{Variance decomposition} 
The (co)variance (trace) of the estimator decomposes as
\begin{equation*}
\Var(\hat{g}(s,a))
=
\underbrace{\E_{s\sim d_\rho^{\pi_\theta}}\!\left[\Var_{a\sim\mu}(\hat{g}(s,a)\mid s)\right]}_{\sigma^2_{\mathrm{action}}(\mu)}
+
\underbrace{\Var_{s\sim d_\rho^{\pi_\theta}}\!\big(\tfrac{1}{1-\gamma} \cdot
\E_{a\sim\pi_\theta}
\left[
\nabla_\theta \log \pi_\theta(a\mid s)\, Q^{\pi_\theta}(s,a)
\right] \big)}_{\sigma^2_{\mathrm{state}}}.
\end{equation*}
Note that the state variance term $\sigma^2_{\mathrm{state}}$ is independent of $\mu$ (due to the change of measure technique according to (\ref{change_measure})), thus behavior policy optimization can only reduce the action-level variance $\sigma^2_{\mathrm{action}}(\mu)$.

\paragraph{Action-level objective}

For any state $s$, define the conditional second moment
\begin{equation*}
\mathcal{V}_\mu(s)
:=
\dfrac{1}{(1-\gamma)^2}
\int
\frac{\pi_\theta(a\mid s)^2}{\mu(a\mid s)}\cdot
\psi(s,a)\,\mathrm{d}a,
\quad
\psi(s,a)
:=
\|\nabla\log\pi_\theta(a\mid s)\|^2 Q^{\pi_\theta}(s,a)^2.
\end{equation*}
Let $h(\theta,s):=\mathbb{E}_{a\sim\mu}[\hat g(s,a)\mid s]$. Since $\Var(\hat{g}(s,a)\mid s)=\mathcal{V}_\mu(s)-\|h(\theta,s)\|^2$ and $h(\theta,s)$ does not depend on $\mu$, minimizing the action-level variance is \emph{equivalent to} minimizing $\mathcal{V}_\mu(s)$. The following lemma  provides the closed-form of the optimal behavior policy based on the Cauchy-Schwarz inequality according to standard importance sampling literature.

\begin{lemma}[Optimal behavior policy]\label{lem:bpo}
Under (\textbf{A1}), for each state $s$ the optimal behavior policy $\mu^\star$ minimizing $\mathcal{V}_\mu(s)$ is
\begin{equation*}
\mu^{\star}(a\mid s)\;=\;\dfrac{\pitheta(a\mid s)\sqrt{\psi(s,a)}}{Z(s)},
\qquad Z(s)\;:=\;\int_\mathcal{A}\pitheta(a\mid s)\sqrt{\psi(s,a)}\,\mathrm{d}a.
\end{equation*}
Equivalently, $\mu^{\star}(a\mid s)\propto\pitheta(a\mid s)\cdot \|\nabla_\theta\log\pitheta(a\mid s)\|\cdot|\Qpi(s,a)|$. The per-state variance reduction against on-policy is
\begin{equation}
\mathcal{V}_{\pitheta}(s)-\mathcal{V}_{\mu^{\star}}(s)
\;=\;\frac{1}{(1-\gamma)^2}\,\Var_{a\sim\pitheta}\!\big[\sqrt{\psi(s,a)}\big]\;\geq\;0.
\label{eq:gap}
\end{equation}
with strict inequality whenever $\psi(s,\cdot)$ is non-constant on its support.
\end{lemma}

The optimal behavior policy reweighs actions according to their contribution to the gradient variance, as captured by $\psi(s,a)=\|\nabla_\theta \log \pitheta(a\mid s)\|^2 \Qpi(s,a)^2$, thereby prioritizing actions that both \emph{strongly influence the policy} (large score norm) and have \emph{large value magnitude}. This highlights that policy gradient variance depends jointly on the \emph{state-action value} and \emph{policy sensitivity}.

\section{Convergence under Exact Oracles}
\label{sec:exact}

We first analyze the ideal benchmark in which the critic oracle returns the exact value $Q^{\pi_{\theta_i}}$, the behavior oracle can be sampled directly from the optimal $\mu_i^\star$ at each iteration $i=1,2,\cdots,N$. The purpose of this section is to isolate the variance-reduction effect of AL-BPO without any approximation error to better illustrate how AL-BPO benefits the convergence speed.

\begin{algorithm}[htbp]
\caption{Policy Gradient with AL-BPO (exact oracles).}\label{alg:exact}
\begin{algorithmic}[1]
\Require Initial $\theta_1$; step size $\eta$; number of iterations $N$; distribution $\rho$.
\For{$i = 1, 2,\cdots, N$}
    \State \textbf{Phase 1 (State sampling):} Obtain $\tilde{s}_i \sim d^{\pi_{\theta_i}}_\rho$ via trajectory rollout by first initialize $t=0$ and then:
    \begin{itemize}
    \item[(1)] Draw ${s}_t \sim \rho$.
    \item[(2)] Repeat: with prob.\ $1-\gamma$ stop, return $\tilde{s}_i = {s}_t$; else: draw $a_t^{\mathrm{env}} \sim \pi_{\theta_i}(\cdot|{s}_{t})$, query ${s}_{t+1} \sim \mathbb{P}(\cdot|{s}_{t},a_t^{\mathrm{env}})$, update $t \leftarrow t+1$.
    \end{itemize}
    \State \textbf{Phase 2 (AL-BPO action sampling):} At state $\tilde{s}_i$,
    \begin{itemize}
    \item[(1)] Compute $\psi_i(\tilde{s}_i, a) = \|\nabla_\theta\log\pi_{\theta_i}(a \mid \tilde{s}_i)\|^2  \cdot Q^{\pi_{\theta_i}}(\tilde{s}_i,a)^2$ via the exact critic oracle \textbf{(O3)}.
    \item[(2)] Compute $\mu^\star_i(a \mid \tilde{s}_i) \propto \pi_{\theta_i}(a \mid \tilde{s}_i)\sqrt{\psi_i(\tilde{s}_i,a)}$ via the exact behavior oracle \textbf{(O4)}.
    \item[(3)] Sample $a_i^{\mathrm{pg}} \sim \mu^\star_i(\cdot \mid \tilde{s}_i)$.
    \end{itemize}
    \State \textbf{Phase 3 (Gradient estimate and update):}
    $$
    \hat{g}_i(\tilde{s}_i,a_i^{\mathrm{pg}}) = \dfrac{1}{1-\gamma}\cdot\dfrac{\pi_{\theta_i}(a_i^{\mathrm{pg}} \mid \tilde{s}_i)}{\mu^\star_i(a_i^{\mathrm{pg}} \mid \tilde{s}_i)}\cdot\nabla_\theta\log\pi_{\theta_i}(a_i^{\mathrm{pg}}\mid\tilde{s}_i)\cdot Q^{\pi_{\theta_i}}(\tilde{s}_i, a_i^{\mathrm{pg}}).
    $$
    \State Update
    $$\theta_{i+1} = \theta_i + \eta \cdot \hat{g}_i(\tilde{s}_i,a_i^{\mathrm{pg}}).$$
\EndFor \\
\Return $\theta_{N+1}$
\end{algorithmic}
\end{algorithm}

We have the following property holds for the estimator under Algorithm \ref{alg:exact}.

\begin{proposition}\label{prop:correct}
Under \textbf{(O1)}--\textbf{(O4)} and \textbf{(A1)}--\textbf{(A3)}, for each iteration $i$: (i) the policy gradient estimator is unbiased, i.e., $\E[\hat g_i(\tilde s_i,a_i^{\mathrm{pg}}) \mid \theta_i]=\nabla J(\theta_i)$; (ii) the behavior policy $\mu_i^\star$ minimizes the conditional second moment $\E[\|\hat g_i(\tilde s_i,a_i^{\mathrm{pg}})\|^2 \mid \tilde s_i,\theta_i]$.
\end{proposition}
Thus Algorithm~\ref{alg:exact} is simply stochastic gradient ascent with an unbiased gradient estimator and a variance-optimal action-sampling distribution. %

For any behavior policy sequence $\boldsymbol{\mu}:=\{\mu_i\}_{i=1}^{N}$, let $\hat g_i^{(\mu_i)}$ denote the policy gradient estimator at iteration $i$ constructed from $\tilde s_i\sim d_\rho^{\pi_{\theta_i}}$ and $a_i^{\mathrm{pg}}\sim \mu_i(\cdot\mid \tilde s_i)$. Define the conditional variance
\[
\begin{aligned}
\sigma^2(\mu_i,\theta_i)
&:= \E\!\left[\left\|\hat g_i^{(\mu_i)}-\nabla_\theta J(\theta_i)\right\|^2\,\middle|\,\theta_i\right]\\
&=\E[\|\hat g_i^{(\mu_i)}\|^2\mid\theta_i]-\|\nabla_\theta J(\theta_i)\|^2,\\
\bar{\sigma}^2_N(\boldsymbol{\mu})
&:=\dfrac{1}{N}\sum_{i=1}^{N}\E[\sigma^2(\mu_i,\theta_i)].
\end{aligned}
\]
where the equality holds by the unbiasedness of $\hat g_i^{(\mu_i)}$. We have the following convergence holds.

\begin{theorem}[Convergence under exact oracles]\label{thm:conv-exact}
Suppose \textbf{(O1)}--\textbf{(O4)} hold. Under \textbf{(A1)}--\textbf{(A3)}, assume $\bar{\sigma}^2_N(\mu^\star)<\infty$. If $\eta\le 1/(2\Ltil)$, then Algorithm~\ref{alg:exact} satisfies
\begin{equation}
\dfrac{1}{N}\sum_{i=1}^{N}\E\|\nabla_\theta J(\theta_i)\|^2
\;\le\;
\frac{2(J^\star-J(\theta_1))}{\eta N}
+
\Ltil\,\eta\,\bar{\sigma}^2_N(\boldsymbol{\mu^\star}).
\label{eq:conv-exact}
\end{equation}
\end{theorem}

\begin{corollary}[Improvement over on-policy sampling]\label{cor:gap}
Let $\boldsymbol{\pi}:=\{\pi_{\theta_i}\}_{i=1}^{N}$ denote the on-policy behavior sequence. Then
\begin{equation*}
\bar{\sigma}^2_N(\boldsymbol{\pi})-\bar{\sigma}^2_N(\boldsymbol{\mu}^\star)
=
\dfrac{1}{(1-\gamma)^2N}
\sum_{i=1}^{N}
\E_{s\sim d_\rho^{\pi_{\theta_i}}}
\!\left[
\Var_{a \sim \pi_{\theta_i}(\cdot\mid s)}
\sqrt{\psi_i(s,a)}
\right]
\ge 0.
\end{equation*}
Hence the variance term in Theorem~\ref{thm:conv-exact} is always no greater than the on-policy policy gradient.
\end{corollary}

In the exact-oracle benchmark, AL-BPO is therefore not merely a reparameterization of policy gradient: it strictly improves the SGD constant by optimally reducing the action-level variance at the returned state. 

We note that the per-state gap~\eqref{eq:gap} is sharp: by Cauchy--Schwarz, no behavior policy satisfying coverage~\textbf{(A1)} attains a smaller conditional second moment than $\mu_i^\star$, so $\bar\sigma^2_N(\boldsymbol{\mu}^\star)$ is the smallest variance constant achievable in Theorem~\ref{thm:conv-exact} over all admissible behavior sequences. Since Theorem~\ref{thm:conv-exact} differs from the standard nonconvex SGD analysis \citep{ghadimi2013sgd} only through this variance constant, AL-BPO retains the optimal $\mathcal{O}(1/\sqrt{N})$ rate at $\eta=\Theta(1/\sqrt{N})$ and improves only the leading constant, which isolates a clean variance-reduction effect rather than a rate improvement.

\paragraph{When does AL-BPO help most?}
The variance gap $\Var_{a\sim\pitheta}[\sqrt{\psi(s,a)}]$ in Lemma~\ref{lem:bpo} is large whenever $\psi(s,a)=\|\nabla_\theta\log\pitheta(a\mid s)\|^2\Qpi(s,a)^2$ varies strongly across actions, which arises in three representative regimes:
\begin{itemize}[noitemsep, topsep=0pt, left=1em]
\item \emph{Heavy-tailed critic.} When $\Qpi(s,\cdot)$ has high spread across actions, a small fraction of actions carries most of the gradient signal; AL-BPO concentrates samples on these informative actions, whereas on-policy sampling allocates queries in proportion to $\pitheta$.
\item \emph{Action-dependent score.} When the score $\|\nabla_\theta\log\pitheta(a\mid s)\|$ varies strongly with $a$, some actions carry much more of the gradient signal than others. AL-BPO samples more frequently from these high-leverage actions, whereas on-policy sampling allocates queries in proportion to $\pitheta$. The Gaussian policy $\pitheta=\mathcal{N}(\theta^\top s,\sigma^2)$ is a canonical instance of this regime, with $\|\nabla_\theta\log\pitheta(a\mid s)\|\propto|a-\theta^\top s|$ scaling linearly in the deviation from the mean.
\item \emph{Heavy-tailed rewards.} Reward functions that penalize suboptimal actions superlinearly amplify the spread of both the critic and the score. Section~\ref{sec:exp} and Appendix \ref{app:exp} confirms a monotonically growing AL-BPO advantage with the reward tail heaviness.
\end{itemize}
Conversely, AL-BPO offers little benefit when $\psi(s,\cdot)$ is approximately constant on the support of $\pitheta$.

\section{Convergence with Approximate Oracles}
\label{sec:approx}

In practice, both \textbf{(O3)} and \textbf{(O4)} of Section~\ref{sec:exact} may fail, since critics are learned from finite data, and $\mu_i^\star$ may have no closed-form normalization and would need to be re-fitted as $\theta_i,\hat Q_i$ evolve. We therefore replace them by a $\xi$-approximate critic and a parametric behavior family defined below.

\paragraph{Approximate oracles}
We replace \textbf{(O3)} by the approximate critic oracle
$$
\textbf{(O3$'$)}\qquad
\sup_{a\in\mathcal A}
\bigl|
\hat Q_i(s,a)-Q^{\pi_{\theta_i}}(s,a)
\bigr|
\le \xi
\quad
\text{for every visited state } s .
$$
Here we treat the approximate critic as a given oracle to isolate the effect of behavior-policy optimization in the theoretical analysis. Appendix~\ref{app:behavior-assumptions} discusses the tracking assumptions, and Appendix~\ref{app:critic-relaxation} further gives a score-weighted mean-squared relaxation of critic accuracy. Later in Appendix~\ref{app:alg-extensions} we provide practical AL-BPO implementations with a TD critic for MDPs and with group-relative advantages in GRPO for LLM post-training. We also replace \textbf{(O4)} by a parametric behavior oracle
$$
\textbf{(O4$'$)}\qquad
\text{for any visited state } s \text{ and parameter } \beta,
\text{ sample } a^{\mathrm{pg}}\sim \mu_\beta(\cdot\mid s).
$$

Since coverage \textbf{(A1)} depends on the choice of $\mu_\beta$ and may fail in practice, we enforce it by deploying:
\begin{equation}
\bar\mu_{\beta,\theta}(a\mid s)
=
(1-\eps_{\mathrm{mix}}) \cdot \mu_\beta(a\mid s)
+
\eps_{\mathrm{mix}} \cdot \pi_\theta(a\mid s),
\qquad
\eps_{\mathrm{mix}}\in(0,1],
\label{eq:def-mixture}
\end{equation}
thus \textbf{(A1)} is always satisfied under the constructed behavior policy $\bar\mu_{\beta,\theta}$. The mixture retains at least a $1-\varepsilon_{\mathrm{mix}}$ fraction of any improvement from a coverage-satisfying behavior policy (Appendix~\ref{app:coverage-loss}). Appendix~\ref{app:proposal-diagnostic} will empirically quantify the losses due to the coverage mixture, family restrictions, and behavior optimization.

\paragraph{Practical objective and best-in family behavior}

Define the plug-in quantity $\hat\psi_i(s,a) := \|\nabla_\theta\log\pi_{\theta_i}(a\mid s)\|^2\, \hat Q_i(s,a)^2$.
For any coverage-satisfying behavior policy $\mu$, define the plug-in per-state second moment $\hat{\mathcal V}^{(i)}_\mu(s) :=
\dfrac{1}{(1-\gamma)^2}
\int_{\mathcal A}
\frac{\pi_{\theta_i}(a\mid s)^2}{\mu(a\mid s)}\hat\psi_i(s,a)\,\mathrm{d}a$. As in Section~\ref{sec:exact}, once $\theta_i,\hat Q_i$ are fixed, the behavior policy affects only the action-level variance, so minimizing action-level variance reduces to minimizing $\hat{\mathcal V}^{(i)}_\mu(s)$.

When the behavior policy is restricted to the parametric family
$\{\mu_\beta:\beta\in\mathcal B\}$, and coverage is enforced through the deployed mixture
$\bar\mu_{\beta,\theta_i}$, this induces the stage-wise objective
\begin{equation*}
F_i(\beta)
:=
\E_{s\sim d_\rho^{\pi_{\theta_i}}}
\bigl[
\hat{\mathcal V}^{(i)}_{\bar\mu_{\beta,\theta_i}}(s)
\bigr]
=
\dfrac{1}{(1-\gamma)^2}\,
\E_{s\sim d_\rho^{\pi_{\theta_i}},\, a \sim \bar\mu_{\beta,\theta_i}(\cdot\mid s)}
\left[
\left(
\frac{\pi_{\theta_i}(a\mid s)}{\bar\mu_{\beta,\theta_i}(a\mid s)}
\right)^2
\hat\psi_i(s,a)
\right].
\end{equation*}
Thus, $F_i(\beta)$ is exactly the plug-in analogue of the action-level variance objective
from the exact-oracle setting restricted to the deployed parametric behavior family. Let $\beta_i^\star \in \arg\min_{\beta \in \mathcal{B}} F_i(\beta)$ denote the best behavior policy within the chosen parametric family.

\paragraph{Single-step behavior update}

The best response $\beta_i^\star$ is generally not available in closed form, and solving $\min_{\beta \in \mathcal{B}} F_i(\beta)$ exactly at every outer iteration would introduce an expensive inner loop. Instead, we freeze $(\theta_i,\hat Q_i)$ and take a single stochastic gradient step on $F_i(\beta)$.

Specifically, after drawing $\tilde s_i\sim d_\rho^{\pi_{\theta_i}}$ and sampling an action
$a_i^{\mathrm{pg}}\sim \bar\mu_{\beta_i,\theta_i}(\cdot\mid \tilde s_i)$, we define
\begin{equation}
\hat d_i(\tilde{s}_i, a_i^{\mathrm{pg}})
:=
-\dfrac{1}{(1-\gamma)^2}
\left(
\dfrac{\pi_{\theta_i}(a_i^{\mathrm{pg}}\mid \tilde s_i)}
     {\bar\mu_{\beta_i,\theta_i}(a_i^{\mathrm{pg}}\mid \tilde s_i)}
\right)^2
\hat\psi_i(\tilde s_i,a_i^{\mathrm{pg}}) \cdot
\nabla_\beta
\log \bar\mu_{\beta_i,\theta_i}(a_i^{\mathrm{pg}}\mid \tilde s_i).
\label{eq:bpo-single-grad}
\end{equation}
$\hat d_i(\tilde{s}_i, a_i^{\mathrm{pg}})$ is an unbiased gradient estimator, i.e., $\E[\hat d_i(\tilde{s}_i, a_i^{\mathrm{pg}})\mid \theta_i,\beta_i]
= \nabla_\beta F_i(\beta_i)$, and for given step size $\eta_\beta>0$, the behavior parameter is updated by
\begin{equation}
\beta_{i+1}
=
\beta_i-\eta_\beta\cdot \hat d_i(\tilde{s}_i, a_i^{\mathrm{pg}}).
\label{eq:beta-update}
\end{equation}
Thus the behavior policy does not solve the stage-wise BPO problem exactly at iteration $i$; instead, it tracks the moving minimizer $\beta_i^\star$ over time. To quantify this optimization gap, we define the average tracking error $\varepsilon_{\mathrm{track},N}
:=
\dfrac{1}{N}\sum_{i=1}^{N}
\E\bigl[F_i(\beta_i)-F_i(\beta_i^\star)\bigr]$. This term measures the variance overhead from using a single-step behavior update per iteration. Let $m_i := \E[\hat g_i(\tilde{s}_i,a_i^{\mathrm{pg}})\mid \theta_i,\beta_i]$ and $\hat\sigma_i^2(\beta) := \E[\|\hat g_i(\tilde{s}_i,a_i^{\mathrm{pg}})-m_i\|^2 \mid \theta_i,\beta_i=\beta]$. Since $m_i$ does not depend on $\beta$, $F_i(\beta)=\hat\sigma_i^2(\beta)+\|m_i\|^2$, so $\varepsilon_{\mathrm{track},N}$ is exactly the average excess action-level variance from using $\beta_i$ instead of $\beta_i^\star$.

\paragraph{Actor and behavior updates}

At iteration $i$, the actor uses the currently deployed behavior policy
$\bar\mu_{\beta_i,\theta_i}$ to sample the action
$a_i^{\mathrm{pg}}\sim \bar\mu_{\beta_i,\theta_i}(\cdot\mid \tilde s_i)$ for policy gradient estimator and forms
\begin{equation}
\hat g_i(\tilde{s}_i, a_i^{\mathrm{pg}})
=
\dfrac{1}{1-\gamma}
\dfrac{\pi_{\theta_i}(a_i^{\mathrm{pg}}\mid \tilde s_i)}
     {\bar\mu_{\beta_i,\theta_i}(a_i^{\mathrm{pg}}\mid \tilde s_i)}
\nabla_\theta \log \pi_{\theta_i}(a_i^{\mathrm{pg}}\mid \tilde s_i)\,
\hat Q_i(\tilde s_i,a_i^{\mathrm{pg}}),
\label{eq:actor-grad}
\end{equation}
followed by the actor update $\theta_{i+1} = \theta_i+ \eta \cdot \hat g_i(\tilde{s}_i, a_i^{\mathrm{pg}})$ with step size $\eta$. In the meantime, the behavior policy takes a single stochastic gradient step on $F_i$ following the same $(\tilde s, a_i^{\mathrm{pg}})$. We calculate $\hat d_i(\tilde s, a_i^{\mathrm{pg}})$ as in \eqref{eq:bpo-single-grad}, and update the behavior with step size $\eta_\beta$ via (\ref{eq:beta-update}). Thus, the algorithm with approximate oracles is given as follows in Algorithm \ref{alg:practical-bpo}.

\begin{algorithm}[htbp]
\caption{Policy Gradient with AL-BPO (approximate oracles)}
\label{alg:practical-bpo}
\begin{algorithmic}[1]
\Require Initial $(\theta_1,\beta_1)$; actor step size $\eta$; behavior step size $\eta_\beta$; iterations $N$; initial distribution $\rho$.
\For{$i=1,2,\cdots,N$}
  \State \textbf{Phase 1 (State sampling):}
  Draw $\tilde s_i\sim d_\rho^{\pi_{\theta_i}}$ by the geometric-stopping rollout using \textbf{(O1)}--\textbf{(O2)} as that in Algorithm \ref{alg:exact} Phase 1.
  \State \textbf{Phase 2 (AL-BPO action sampling):} At state $\tilde{s}_i$, sample action $a_i^{\mathrm{pg}}
  \sim
  \bar\mu_{\beta_i,\theta_i}(\cdot\mid \tilde s_i)$.
  \State \textbf{Phase 3 (Gradient estimate and update):}
  Compute the actor's gradient estimator $\hat g_i(\tilde{s}_i, a_i^{\mathrm{pg}})$ by \eqref{eq:actor-grad}, and the behavior gradient estimator $\hat d_i(\tilde{s}_i, a_i^{\mathrm{pg}})$ by \eqref{eq:bpo-single-grad}.
  \State Update
    $$
  \theta_{i+1}=\theta_i+\eta\cdot \hat g_i(\tilde{s}_i, a_i^{\mathrm{pg}}),
  \qquad
  \beta_{i+1}=\beta_i-\eta_\beta\cdot \hat d_i(\tilde{s}_i, a_i^{\mathrm{pg}}).
  $$
\EndFor \\
\Return $\theta_{N+1}$
\end{algorithmic}
\end{algorithm}

\begin{theorem}[Convergence under approximate oracles]
\label{thm:conv-approx}
Suppose \textbf{(O1)}--\textbf{(O2)}, \textbf{(O3$'$)}, and \textbf{(O4$'$)} hold, and under \textbf{(A1)}--\textbf{(A3)}. Let $B:=\frac{G\xi}{1-\gamma}$. For $\boldsymbol{\beta}^\star := \{\beta^\star_i\}_{i=1}^N$, define the average action-level variance under the stage-wise optimal behavior policy $\beta_i^\star$ by $\bar{\hat\sigma}_N^2(\boldsymbol{\beta}^\star) := \frac{1}{N}\sum_{i=1}^{N}
\E\!\left[\hat\sigma_i^2(\beta_i^\star)\right]$. If the actor step size satisfies $\eta\le 1/(2\Ltil)$ and $\bar{\hat\sigma}_N^2(\boldsymbol{\beta}^\star)<\infty$, then Algorithm~\ref{alg:practical-bpo} satisfies
\begin{equation}
\dfrac{1}{N}\sum_{i=1}^{N}\E\|\nabla_\theta J(\theta_i)\|^2
\;\le\;
\dfrac{2(J^\star-J(\theta_1))}{\eta N}
\;+\;
\Ltil\,\eta\,\bar{\hat\sigma}_N^2(\boldsymbol{\beta}^\star)
\;+\;
\Ltil\,\eta\,\varepsilon_{\mathrm{track},N}
\;+\;
B^2.
\label{eq:conv-approx-final}
\end{equation}
\end{theorem}

When $\xi=0$ and $\varepsilon_{\mathrm{track},N}=0$, the bound reduces to the exact-oracle form of Theorem~\ref{thm:conv-exact} with the variance constant $\bar\sigma_N^2(\boldsymbol{\mu}^\star)$ replaced by $\bar{\hat\sigma}_N^2(\boldsymbol{\beta}^\star)\ge\bar\sigma_N^2(\boldsymbol{\mu}^\star)$. The non-negative difference is the \emph{expressiveness gap} of the parametric family $\{\bar\mu_{\beta,\theta}\}$: it vanishes when the family contains $\mu_i^\star$ at every iteration and grows when the family is too restrictive.

Theorem~\ref{thm:conv-approx} isolates the effect of the single-step behavior update through the residual term $\varepsilon_{\mathrm{track},N}$, which cleanly separates the actor-side convergence argument from the behavior-side optimization argument. To understand when the practical algorithm nearly matches the stage-wise optimal behavior policy benchmark, it remains to bound $\varepsilon_{\mathrm{track},N}$. To make this term explicit, we impose additional regularity conditions on the stage-wise behavior objective $F_i(\beta)$. The next proposition shows that the tracking error is controllable whenever the behavior-side optimization problem is well-conditioned.

\begin{proposition}[Tracking-error bound]
\label{prop:track}
Suppose conditions \textbf{(B1)}--\textbf{(B4)} (stated in Appendix~\ref{app:proofs}) hold for the behavior-side optimization, and the actor and behavior step sizes satisfy $\eta\le 1/(2\Ltil)$ and $\eta_\beta\le 1/(2L_\beta)$. Then
\begin{equation}
\varepsilon_{\mathrm{track},N}
\;\lesssim\;
\frac{\E\|\beta_1-\beta_1^\star\|_2^2}{\eta_\beta\, N}
\;+\;
\eta_\beta\
\;+\;
\frac{\eta^2}{\eta_\beta^2},
\label{eq:track-bound}
\end{equation}
where $\lesssim$ hides the numerical constants related with \textbf{(B1)}--\textbf{(B4)} (see Appendix~\ref{app:proofs} for details).
\end{proposition}

Each term in~\eqref{eq:track-bound} has a clear interpretation: the first decays as $1/(\eta_\beta N)$ from geometric forgetting of the behavior initialization; the second scales linearly with $\eta_\beta$ and is the steady-state noise floor of constant stepsize SGD on $F_i$ (with the gradient-noise variance of $\hat d_i$ absorbed into $\lesssim$); the third $\eta^2/\eta_\beta^2$ captures the drift of the moving target $\beta_i^\star$ induced by the actor update. This drift term reveals an inherent \emph{two-timescale} structure, and making it vanish requires $\eta\ll\eta_\beta$, so that the actor evolves slowly enough for the behavior parameter to track its stage-wise optimum. The behavior step size $\eta_\beta$ here plays the same fast-timescale role as the critic step size in standard two-timescale actor-critic analyses: behavior and critic updates run on the fast timescale at comparable order, both faster than the actor on the slow timescale. Combining Proposition~\ref{prop:track} with Theorem~\ref{thm:conv-approx}, choosing $\eta=\Theta(N^{-1/2})$ together with $\eta_\beta=\Theta(N^{-1/3})$ optimally balances the latter two contributions of $\varepsilon_{\mathrm{track},N}$ at $\Theta(N^{-1/3})$, so $\eta\,\varepsilon_{\mathrm{track},N}=O(N^{-5/6})$ is dominated by the $\Theta(N^{-1/2})$ actor-side terms in~\eqref{eq:conv-approx-final}. The algorithm therefore attains the standard nonconvex-SGD stationarity rate $O(N^{-1/2})$ up to the constant critic bias floor $B^2$. AL-BPO's benefit lies in the variance constant $\bar{\hat\sigma}_N^2(\boldsymbol{\beta}^\star)$: including $\pitheta$ in the family makes this benchmark no larger than its on-policy counterpart, with strict improvement when the family contains a strictly better behavior policy.

\section{Experiments}
\label{sec:exp}

We first use synthetic environments to examine the variance reduction and convergence benefits of AL-BPO. We then apply AL-BPO to GRPO post-training for RF antenna design and evaluate the resulting designs with full-wave electromagnetic simulations.

\subsection{Synthetic Study}
\label{sec:synthetic-study}

\paragraph{Environments} We consider (i) a continuous-action contextual bandit ($\gamma=0$) with state $s \sim \mathcal{N}(0, I_d)$ for $d=4$; action $a \in \mathbb{R}$ and reward
$r(s, a) = -(a - w^{\top} s)^{4}/4$, where $w \in \mathbb{R}^{d}$
is a fixed weight vector drawn from $\mathcal{N}(0, I_{d}/d)$. The optimal action at state $s$ is thus $w^{\top}s$. Setting $\gamma=0$ collapses
$d^{\pi_\theta}_\rho$ to $\rho = \mathcal{N}(0, I_d)$ and the critic $\hat Q_i = r$ (thus $\xi=0$ and the $B^{2}$ term in (\ref{eq:conv-approx-final}) vanishes); and (ii) a continuous-action MDP with $\gamma=0.9$ with the same per-step reward and action-independent linear-Gaussian dynamics $s_{t+1} = A s_t + \varepsilon_t$, where $A \in \mathbb{R}^{d\times d}$ has spectral radius $0.9$ to make the system dynamics stable yet non-trivially correlated, and $\varepsilon_t \sim \mathcal{N}(0, \sigma_\varepsilon^2 I_d)$ with $\sigma_\varepsilon = 0.5$. The critic $\hat V$ is a linear function on quadratic state features, fit by ridge regression (see Appendix~\ref{app:exp} for details). We vary the reward to $r(s, a) = -(a - w^{\top} s)^{p}/p$ with $p \in \{2,4,6\}$ to study the effect of reward tail heaviness and shows AL-BPO's advantage over on-policy grows monotonically with $p$ (Appendix~\ref{app:exp}).

\paragraph{Algorithms} The actor policy is $\pi_\theta(\cdot\mid s)=\mathcal{N}(\theta^\top s, 1)$. We compare four choices of the behavior: \textbf{B1 (On-policy)} $\mu_\beta = \pi_\theta$; \textbf{B2 (Fixed Uniform Behavior)} $\mu_{\beta} \equiv \mathrm{Unif}[-10, 10]$; \textbf{B3 (Fixed Gaussian Behavior)}  $\mu_\beta \equiv \mathcal{N}(0, 25)$; \textbf{B4 (Our AL-BPO under Algorithm \ref{alg:practical-bpo})} $\mu_{\beta}(\cdot\mid s) = \mathcal{N}(\theta^{\top} s,\,\sigma_{\beta}^{2})$ with a single learned scalar $\sigma_\beta$ (initialized to $1$) updated following the behavior gradient (\ref{eq:bpo-single-grad}).

\begin{figure}[htbp]
  \centering
  \includegraphics[width=\textwidth]{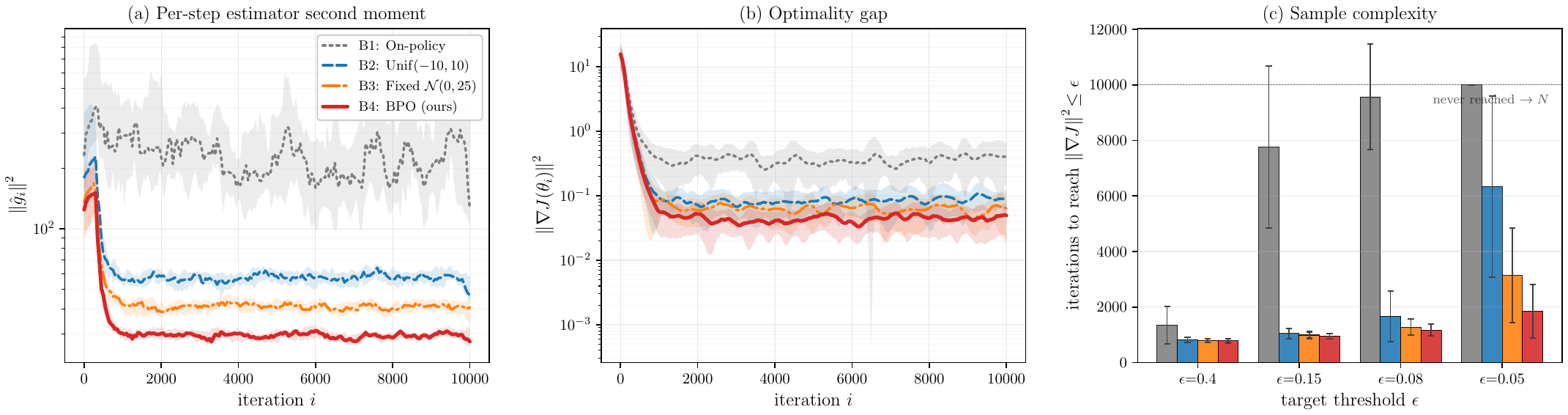}
  \includegraphics[width=\textwidth]{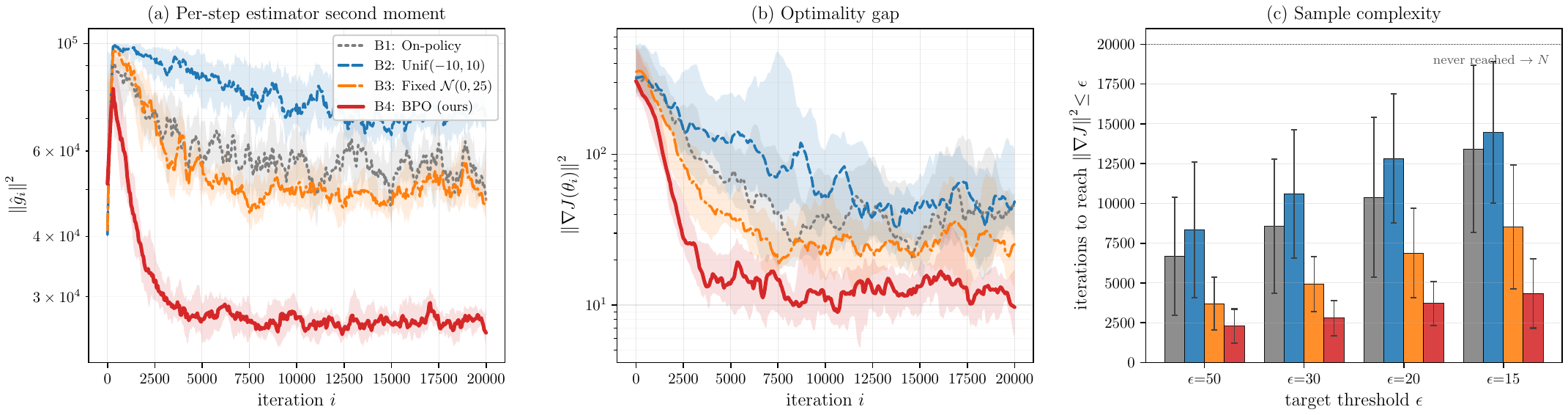}
  \caption{%
  Top for contextual bandit; bottom for MDP with $\gamma=0.9$ (bands cover 25–75 percentiles in panels (a)-(b), see Appendix \ref{app:exp}). \textbf{(a)} Second moment $\|\hat g_i\|^{2}$ of the policy gradient estimator (\ref{eq:actor-grad}). \textbf{(b)} Squared gradient norm $\|\nabla J(\theta_i)\|^{2}$ versus iteration. \textbf{(c)} Iterations needed to reach
  $\|\nabla J(\theta_i)\|^{2}\leq \epsilon$.}
  \label{fig:bpo-quartic}
\end{figure}

All the above algorithms use the same actor update and apply the same mixture following (\ref{eq:def-mixture}) with $\varepsilon_{\mathrm{mix}}=0.1$. Each run uses $N=10000$ iterations for $\gamma=0$ and $N=20000$ for $\gamma=0.9$, repeated over $20$ random seeds. Actor and behavior step sizes per environment are listed in Appendix Table~\ref{tab:hyper}. The results are presented in Figure~\ref{fig:bpo-quartic}. We additionally ablate $\varepsilon_{\mathrm{mix}}\in\{0,0.05,0.1,0.2,0.5\}$ and find AL-BPO robust for $\varepsilon_{\mathrm{mix}}\in[0,0.2]$, degrading only as $\varepsilon_{\mathrm{mix}}\to 0.5$ (Appendix~\ref{app:exp}).

Figure~\ref{fig:bpo-quartic} confirms the advantage of AL-BPO illustrated before. Panel~(a) visualizes the variance constant entering Theorem~\ref{thm:conv-approx}: \textbf{B4} attains the smallest empirical second moment $\|\hat g_{i}\|^{2}$; Panel~(b) shows the variance ordering carries over to the gradient norm $\|\nabla J(\theta_{i})\|^{2}$: \textbf{B4} reaches the lowest level; Panel~(c) translates this into sample complexity, where \textbf{B4} requires the minimum iterations.

\begin{figure}[htbp]
  \centering
  \includegraphics[width=\textwidth]{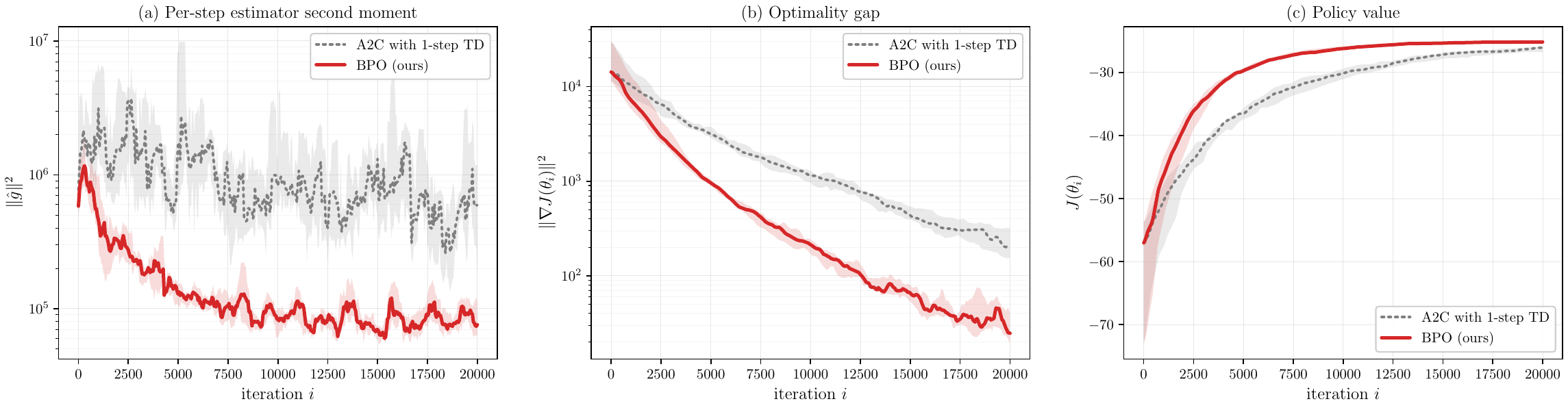}
  \caption{%
  Comparison under the standard online on-policy observation model. Panels~(a)--(b) follow the structure of Figure~\ref{fig:bpo-quartic}; Panel~(c) plots the policy value $J(\theta_i)$ versus iteration.
  }
  \label{fig:robustness}
\end{figure}

\paragraph{Robustness to on-policy observation model} The experiments above sample $\tilde s\sim d^{\pi_\theta}_\rho$ via geometric stopping. To verify that AL-BPO's benefit survives a more practical setup, we replace the geometric rollout with the standard online on-policy observation model: at each iteration, sample one step under $\pi_\theta$ to obtain a single transition, use 1-step TD bootstrapping to update the linear critic $\hat V$. Keeping all other components of Environment~(ii) unchanged, we compare a vanilla A2C-style on-policy actor-critic (with batch size 1) against the same algorithm equipped with AL-BPO. Figure~\ref{fig:robustness} shows that AL-BPO's variance-reduction and convergence advantage carry over to this practical setup.

Besides, we also evaluate AL-BPO on Pendulum-v1 using neural actor,
critic, and behavior networks, with the results summarized in Appendix~\ref{app:pendulum}.

\subsection{LLM Post-Training}
\label{sec:rf-case-study}

To examine AL-BPO in LLM post-training, we integrate it into GRPO and apply the combined procedure to Qwen3-4B-Instruct for one-shot radio-frequency (RF) antenna design. Given a specification of the frequency band, impedance match, and board requirements, the model generates a complete printed circuit board geometry. Training rewards come from finetuned Heaviside-v0~\cite{heaviside2026} augmented with a far-field prediction head. Starting from a supervised fine-tuning (SFT) checkpoint, we train a rank-$16$ LoRA adapter for $500$ updates, each using $32$ prompts and $16$ responses per prompt. GRPO uses group-relative rewards without a learned critic. \footnote{More details on the task, the physics reward, and the resulting antenna designs at \url{https://www.arenaphysica.com/publications/one-shot-antenna-design}}

AL-BPO changes the sampling distribution at one token in one response per group. After a random starting position, we select the first prefix whose largest next-token probability is below $0.99$. The behavior mixture combines the actor's top-$20$ distribution at a learned temperature with the actor in equal proportions, with all other tokens sampled from the actor. A single importance weight, bounded by $2$, corrects the group objective, and the behavior temperature is updated using the squared group-gradient norm. Appendix~\ref{app:grpo-algorithm} provides an illustration of the algorithm.

We evaluate with full-wave Palace simulations on the $470$ of $501$ held-out prompts with simulation evidence for all three policies. Invalid designs receive zero reward. Success requires the requested RF criteria, with total efficiency allowed up to $15$ percentage points below the target. Appendix~\ref{app:rf} gives the full protocol and example designs.

Table~\ref{tab:rf-results} compares Base, SFT, and SFT + AL-BPO, where the last denotes GRPO post-training with AL-BPO. Relative to SFT, mean Palace reward rises from $0.256$ to $0.305$ ($19.1\%$), success increases by $4.9$ percentage points, and the fraction with reward above $0.5$ rises from $28.5\%$ to $35.1\%$. Invalid designs fall from $5.1\%$ to $3.8\%$. These gains, measured with a full-wave simulator separate from the training reward model, demonstrate the use of AL-BPO within GRPO post-training and the improvement of the combined procedure over SFT.

\begin{table}[htbp]
  \centering
  \small
  \setlength{\tabcolsep}{4pt}
  \caption{RF design results for Qwen3-4B-Instruct on $470$ held-out prompts, evaluated with Palace. Brackets give $95\%$ prompt-bootstrap intervals. Reward $>0.5$ reports the fraction scoring above $0.5$.}
  \label{tab:rf-results}
  \begin{tabular}{@{}lcccc@{}}
    \toprule
    Training & Mean reward & Success (\%) & Reward $>0.5$ (\%) & Invalid (\%) \\
    \midrule
    Base & 0.017 & 0.0 & 0.6 & 61.1 \\
         & {\scriptsize[0.010, 0.025]} & {\scriptsize[0.0, 0.0]} & {\scriptsize[0.0, 1.5]} & {\scriptsize[56.6, 65.3]} \\
    SFT & 0.256 & 17.9 & 28.5 & 5.1 \\
        & {\scriptsize[0.227, 0.285]} & {\scriptsize[14.9, 21.1]} & {\scriptsize[25.1, 32.1]} & {\scriptsize[3.2, 7.0]} \\
    SFT + AL-BPO & 0.305 & 22.8 & 35.1 & 3.8 \\
        & {\scriptsize[0.276, 0.335]} & {\scriptsize[19.4, 26.2]} & {\scriptsize[31.5, 38.9]} & {\scriptsize[2.1, 5.7]} \\
    \bottomrule
  \end{tabular}
\end{table}

\vspace{-1.2pt}
\section{Limitations and open questions}
\label{sec:conclusion}

Our theoretical guarantees assume access to a resettable simulator that can be advanced under $\pitheta$, together with a critic oracle that can be queried for any action at each sampled state. These assumptions go beyond access to purely logged data. How AL-BPO performs under standard off-policy data collection remains an open direction. A further direction is to integrate AL-BPO into natural policy gradient, TRPO, and PPO, and investigate whether it improves sample efficiency in theory and practice.

\section*{Acknowledgments}
This work is supported by NSF (CCF-2312205, ECCS-2419564), ONR-13983263 and 2027 New York University Center for Global Economy and Business grant. We thank the anonymous reviewers for constructive feedback. We also thank Pratap Ranade for his visionary insights into the transformative power and opportunity of physical foundation model as both tools and reward verifiers, without which the work would not be possible.

\bibliographystyle{plainnat}
\bibliography{references}

\newpage
\appendix

\section{Related Work}
\label{sec:related}

Our setting synthesizes four lines of related work, each of which supplies one ingredient but none of which, on its own, addresses the action-level behavior policy optimization problem we study.

\paragraph{Off-policy policy gradient}
REINFORCE \citep{williams1992simple}, the PG theorem \citep{sutton1999policygradient}, and early importance-sampled off-policy estimators \citep{precup2000eligibility} established the structural form of PG estimators and the validity of IS correction. \citet{degris2012offpolicyac} made this incremental and online, and \citet{liu2019statecorrection} clarified that correcting only for action ratios is, in general, insufficient. In all of these the behavior policy is \emph{given}; our contribution is to \emph{optimize} it.

\paragraph{Variance reduction for policy gradient}
A long line of work reduces PG variance under fixed on-policy sampling via state-dependent baselines \citep{greensmith2004variance}, advantage estimation \citep{mnih2016asynchronous,schulman2015high}, and action-dependent control variates \citep{liu2024doubly}. These techniques modify the gradient \emph{estimator} for a given sampling distribution, while we note that AL-BPO is orthogonal in that it modifies the sampling distribution itself and is composable with any of them. SVRPG \citep{papini2018svrpg} uses a reference-policy control variate, while SRVR-PG \citep{xu2020srvrpg} recursively updates gradient estimates using importance-corrected differences between successive policies. These methods reduce variance across updates, while AL-BPO optimizes the action-sampling distribution within each update. The mechanisms are therefore complementary.

\paragraph{Doubly robust and OPE-to-PG bridges}
\citet{jiang2016dr,kallus2020drl,zhang2022fqe} study efficient off-policy evaluation via nuisance functions, and \citet{huang2020drpg,xu2021droffpac} explicitly port this technology to policy gradients. The role of our critic oracle is exactly that of a nuisance object in this literature; what is new is that the critic feeds into the design of $\mu$, not only into a control variate.

\paragraph{Behavior-policy optimization and active importance sampling}
\citet{papini2024activeis} address the trajectory-level version of this question: they derive the minimum-variance trajectory proposal and fit it by weighted cross-entropy with defensive IS, handling state distribution shift through trajectory-level importance correction. We instead obtain on-policy state samples through geometric-stopping rollouts and optimize the action-level proposal at the returned state, which yields a per-state closed-form optimum and a single-step IS ratio. \citet{goodall2026bpo} also study behavior policy optimization for off-policy RL but target lower-variance return estimation under standard off-policy collection rather than the action-level proposal at on-policy returned states. The remaining works target policy evaluation rather than the gradient: \citet{hanna2024bps} optimize $\mu$ against the MSE of a value estimator, \citet{mukherjee2022revar} develop oracle reduced-variance data collection in structured MDPs, and \citet{liu2024doubly} jointly design an optimal estimator together with an optimal behavior policy for evaluation.

\paragraph{Stochastic approximation for actor-critic}
Finite-time analyses of actor-critic under dependent sampling \citep{wu2020twotimescaleac,chen2023singletimescaleac} and the broader Markovian-SGD program \citep{doan2020markovsgd,borkar2000ode} provide the convergence templates that our proofs adapt. We deliberately work in the generative / trajectory-rollout regime \citep{kakade2003sample,metelli2023discounted}, which eliminates mixing-time factors and lets the pure AL-BPO benefit be seen in isolation.

\newpage

\section{Proofs and Additional Theoretical Analysis}
\label{app:proofs}

\subsection{Proofs of Main Results}
\label{app:main-proofs}

\begin{proof}[Proof of Lemma \ref{lem:bpo}.]
By Cauchy-Schwarz inequality and under Assumption (\textbf{A1}) (which makes the integrals well-defined), we have
$$
\int_{\mathcal{A}}\pitheta^2(a \mid s)\cdot \psi(s,a)/\mu(a \mid s)\,\mathrm{d}a\cdot\int_{\mathcal{A}}\mu(a \mid s)\,\mathrm{d}a\geq \left(\int_{\mathcal{A}}\pitheta(a \mid s)\sqrt{\psi(s,a)}\,\mathrm{d}a \right)^2=Z(s)^2,
$$ 
with equality holds iff $\mu(a \mid s)\propto\pitheta(a \mid s)\sqrt{\psi(s,a)}$.

For~\eqref{eq:gap}, $\mathcal{V}_{\pitheta}(s)=\E_{\pitheta}[\psi(s,a)]/(1-\gamma)^2$ and $\mathcal{V}_{\mu^{\star}}(s)=(\E_{\pitheta}[\sqrt{\psi(s,a)}])^2/(1-\gamma)^2$, and their difference is exactly $\Var_{\pitheta}[\sqrt{\psi(s,a)}]/(1-\gamma)^2$. 
\end{proof}

\begin{proof}[Proof of Proposition \ref{prop:correct}.]
Fix iteration $i$ and condition on $\theta_i$, by Assumption \textbf{(A1)} we have the importance ratio $\pi_{\theta_i}/\mu_i^{\star}$ is well-defined on the support of $\pi_{\theta_i}(\cdot\mid \tilde s_i)$ for every visited $\tilde s_i$.

\textbf{Unbiasedness.} For any $\tilde s\in\mathcal S$ and any $\mu$ satisfying \textbf{(A1)},
\begin{align*}
\E_{a\sim\mu}\bigl[\hat g_i(\tilde s,a)\,\big|\,\tilde s,\theta_i\bigr]
&=\dfrac{1}{1-\gamma}\int_{\mathcal A}\mu(a\mid\tilde s)\cdot\dfrac{\pi_{\theta_i}(a\mid\tilde s)}{\mu(a\mid\tilde s)}\cdot\nabla_\theta\log\pi_{\theta_i}(a\mid\tilde s)\cdot Q^{\pi_{\theta_i}}(\tilde s,a)\,\mathrm{d}a\\
&=\dfrac{1}{1-\gamma}\int_{\mathcal A}\pi_{\theta_i}(a\mid\tilde s)\nabla_\theta\log\pi_{\theta_i}(a\mid\tilde s)\,Q^{\pi_{\theta_i}}(\tilde s,a)\,\mathrm{d}a,
\end{align*}
where the second equality uses \textbf{(A1)} to cancel the importance ratio. Taking the expectation over $\tilde s\sim d_\rho^{\pi_{\theta_i}}$ then recovers the policy gradient theorem~\eqref{eq:pg}, so $\E[\hat g_i(\tilde s_i,a_i^{\mathrm{pg}})\mid\theta_i]=\nabla_\theta J(\theta_i)$.

\textbf{Variance-optimality.} Conditional on $\tilde s_i$ and $\theta_i$, for any $\mu$ satisfying \textbf{(A1)},
\[
\E_{a\sim\mu}\bigl[\|\hat g_i(\tilde s_i,a)\|^2\,\big|\,\tilde s_i,\theta_i\bigr]
=\dfrac{1}{(1-\gamma)^2}\int_{\mathcal A}\dfrac{\pi_{\theta_i}(a\mid\tilde s_i)^2}{\mu(a\mid\tilde s_i)}\,\psi_i(\tilde s_i,a)\,\mathrm{d}a
=\mathcal V_\mu(\tilde s_i),
\]
which is exactly the per-state second moment of Lemma~\ref{lem:bpo} (applied at $\theta=\theta_i$). By Lemma~\ref{lem:bpo}, the minimizer over $\mu$ satisfying \textbf{(A1)} is $\mu_i^{\star}(\cdot\mid\tilde s_i)\propto\pi_{\theta_i}(\cdot\mid\tilde s_i)\sqrt{\psi_i(\tilde s_i,\cdot)}$, which is the behavior policy used in Algorithm~\ref{alg:exact}.
\end{proof}

\begin{proof}[Proof of Theorem \ref{thm:conv-exact}.] The proof follows the standard nonconvex SGD framework of \citet{ghadimi2013sgd}, instantiated with the unbiasedness and conditional second-moment characterization from Proposition~\ref{prop:correct}. In the remaining proof, we will abbreviate $\hat g_i(\tilde s_i, a_i^{\mathrm{pg}})$ as $\hat g_i$ for simplicity.

\noindent \textbf{Step 1 (descent inequality).} By the $\Ltil$-smoothness of $J$ in \textbf{(A3)} and the update $\theta_{i+1}=\theta_i+\eta\,\hat g_i$,
\[
J(\theta_{i+1}) \;\geq\; J(\theta_i) + \eta\,\langle \nabla_\theta J(\theta_i),\,\hat g_i\rangle - \dfrac{\Ltil\,\eta^2}{2}\|\hat g_i\|^2.
\]
Taking the conditional expectation $\E[\,\cdot\mid\theta_i]$ and applying the unbiasedness $\E[\hat g_i\mid\theta_i]=\nabla_\theta J(\theta_i)$ from Proposition~\ref{prop:correct},
\begin{align}\label{ineq:J}
\E[J(\theta_{i+1})\mid\theta_i] \;\geq\; J(\theta_i) + \eta\,\|\nabla_\theta J(\theta_i)\|^2 - \dfrac{\Ltil\,\eta^2}{2}\,\E[\|\hat g_i\|^2\mid\theta_i].
\end{align}

\noindent \textbf{Step 2 (second-moment decomposition).} Unbiasedness also gives the exact decomposition of $\E[\|\hat g_i\|^2\mid\theta_i] = \|\nabla_\theta J(\theta_i)\|^2 + \sigma^2(\mu_i^\star,\theta_i)$.
Taking it back to (\ref{ineq:J}), we get
\begin{align}\label{ineq:J2}
\E[J(\theta_{i+1})\mid\theta_i] \;\geq\; J(\theta_i) + \eta\Big(1 - \dfrac{\Ltil\,\eta}{2}\Big) \cdot \|\nabla_\theta J(\theta_i)\|^2 - \dfrac{\Ltil\,\eta^2}{2}\,\sigma^2(\mu_i^\star,\theta_i).
\end{align}

\noindent \textbf{Step 3 (telescoping).} Taking total expectation and rearranging of the terms in (\ref{ineq:J2}), we have
\[
\eta\Big(1-\dfrac{\Ltil\,\eta}{2}\Big) \cdot \E\|\nabla_\theta J(\theta_i)\|^2 \;\leq\; \E[J(\theta_{i+1})-J(\theta_i)] + \dfrac{\Ltil\,\eta^2}{2}\,\E[\sigma^2(\mu_i^\star,\theta_i)].
\]
Summing $i=1,\cdots,N$, we have the $J$ summation terms cancel out. Using the fact that $\E[J(\theta_{N+1})]\leq J^\star$ and $\sum_{i=1}^N\E[\sigma^2(\mu_i^\star,\theta_i)] = N\,\bar{\sigma}^2_N(\boldsymbol{\mu^\star})$ by its definition,
\[
\eta\Big(1-\dfrac{\Ltil\,\eta}{2}\Big)\cdot \sum_{i=1}^N \E\|\nabla_\theta J(\theta_i)\|^2 \;\leq\; J^\star - J(\theta_1) + \dfrac{\Ltil\,\eta^2\,N}{2}\,\bar{\sigma}^2_N(\boldsymbol{\mu^\star}).
\]

\noindent \textbf{Step 4 (step-size condition).} Since $\eta\leq 1/(2\Ltil)$, we have $\Ltil\,\eta/2\leq 1/4$, so $1 - \Ltil\eta/2 > 1/2$. Dividing both sides by $\eta(1-\Ltil\eta/2)\,N\geq \eta\,N/2$ yields
\[
\dfrac{1}{N}\sum_{i=1}^N \E\|\nabla_\theta J(\theta_i)\|^2 \;\leq\; \dfrac{2(J^\star - J(\theta_1))}{\eta\,N} + \Ltil\,\eta\,\bar{\sigma}^2_N(\boldsymbol{\mu^\star}),
\]
which is our desired result~\eqref{eq:conv-exact}.
\end{proof}

\begin{proof}[Proof of Corollary \ref{cor:gap}.]
Fix iteration $i$ and $\theta_i$. By Proposition~\ref{prop:correct} and the unbiasedness of $\hat g_i^{(\mu_i)}$ for any $\mu_i$ satisfying \textbf{(A1)},
\[
\sigma^2(\mu_i,\theta_i) \;=\; \E[\|\hat g_i^{(\mu_i)}\|^2\mid\theta_i] - \|\nabla_\theta J(\theta_i)\|^2
\;=\; \E_{\tilde s\sim d_\rho^{\pi_{\theta_i}}}\!\left[\mathcal V_{\mu_i}(\tilde s)\right] - \|\nabla_\theta J(\theta_i)\|^2,
\]
where the second equality uses the per-state second moment computed in the proof of Proposition~\ref{prop:correct}. Subtracting the two cases of $\mu_i=\pi_{\theta_i}$ and $\mu_i=\mu_i^\star$, the $\|\nabla_\theta J(\theta_i)\|^2$ terms cancel and Lemma~\ref{lem:bpo} gives
\begin{align*}
\sigma^2(\pi_{\theta_i},\theta_i) - \sigma^2(\mu_i^\star,\theta_i)
&\;=\; \E_{\tilde s\sim d_\rho^{\pi_{\theta_i}}}\!\left[\mathcal V_{\pi_{\theta_i}}(\tilde s) - \mathcal V_{\mu_i^\star}(\tilde s)\right]\\
&\;=\; \dfrac{1}{(1-\gamma)^2}\,\E_{\tilde s\sim d_\rho^{\pi_{\theta_i}}}\!\left[\Var_{a\sim\pi_{\theta_i}(\cdot\mid\tilde s)}\!\sqrt{\psi_i(\tilde s,a)}\right]\!.
\end{align*}
Taking $\frac{1}{N}\sum_{i=1}^N\E[\cdot]$ on both sides recovers the claimed identity. Non-negativity follows from $\Var\geq 0$, with strict inequality holds whenever there exists some iteration $i$ such that $\psi_i(s,\cdot)$ is non-constant on the support of $\pi_{\theta_i}(\cdot\mid s)$.
\end{proof}

\begin{proof}[Proof of Theorem \ref{thm:conv-approx}.]

The proof extends the argument of Theorem~\ref{thm:conv-exact} in two places: the gradient estimator $\hat g_i$ is now biased (because the critic $\hat Q_i$ is approximate), and the deployed behavior $\bar\mu_{\beta_i,\theta_i}$ may differ from the stage-wise optimum $\bar\mu_{\beta_i^\star,\theta_i}$ within the parametric family. We will handle the two effects in the following separate steps.

\noindent \textbf{Step 1 (bias bound).} Fix iteration $i$ and condition on $(\theta_i,\beta_i)$. The deployed behavior $\bar\mu_{\beta_i,\theta_i}$ satisfies coverage \textbf{(A1)} by construction~\eqref{eq:def-mixture}, so the importance ratio in $\hat g_i$ cancels under the conditional expectation over $a^{\mathrm{pg}}\sim\bar\mu_{\beta_i,\theta_i}(\cdot\mid\tilde s)$ and the conditional expectation of the gradient estimator can be expressed as:
\[
m_i \;=\; \E[\hat g_i\mid\theta_i,\beta_i]
\;=\; \dfrac{1}{1-\gamma}\,\E_{\tilde s\sim d_\rho^{\pi_{\theta_i}}}\!\left[\int_{\mathcal A}\pi_{\theta_i}(a\mid\tilde s)\,\nabla_\theta\log\pi_{\theta_i}(a\mid\tilde s)\,\hat Q_i(\tilde s,a)\,\mathrm{d}a\right]\!.
\]
For fixed $\theta_i$ and $\hat Q_i$, importance weighting makes the conditional mean independent of the behavior parameter. Rewriting the inner integral as an expectation over $a\sim\pi_{\theta_i}(\cdot\mid\tilde s)$,
\begin{equation}
m_i \;=\; \dfrac{1}{1-\gamma}\,\E_{\tilde s\sim d_\rho^{\pi_{\theta_i}},\,a\sim\pi_{\theta_i}(\cdot\mid\tilde s)}\!\left[\nabla_\theta\log\pi_{\theta_i}(a\mid\tilde s)\,\hat Q_i(\tilde s,a)\right]\!.
\label{eq:m-i-onpolicy-form}
\end{equation}
The policy gradient \eqref{eq:pg} has the same form on the same sampling measure, with $\hat Q_i$ replaced by $Q^{\pi_{\theta_i}}$. Subtracting~\eqref{eq:m-i-onpolicy-form} from~\eqref{eq:pg} by linearity of expectation,
\[
m_i - \nabla_\theta J(\theta_i) \;=\; \dfrac{1}{1-\gamma}\,\E_{\tilde s\sim d_\rho^{\pi_{\theta_i}},\,a\sim\pi_{\theta_i}(\cdot\mid\tilde s)}\!\left[\nabla_\theta\log\pi_{\theta_i}(a\mid\tilde s)\cdot\bigl(\hat Q_i(\tilde s,a) - Q^{\pi_{\theta_i}}(\tilde s,a)\bigr)\right]\!.
\]
By taking the norm and applying \textbf{(A2)} ($\|\nabla_\theta\log\pi_{\theta_i}\|\leq G$) and \textbf{(O3$'$)} ($|\hat Q_i - Q^{\pi_{\theta_i}}|\leq \xi$), we have
\[
\|m_i - \nabla_\theta J(\theta_i)\| \;\leq\; \dfrac{G\xi}{1-\gamma} \;=\; B.
\]

\noindent \textbf{Step 2 (descent inequality).} By $\Ltil$-smoothness in \textbf{(A3)} and the actor update $\theta_{i+1}=\theta_i+\eta \cdot \hat g_i$,
\[
J(\theta_{i+1}) \;\geq\; J(\theta_i) + \eta\,\langle\nabla_\theta J(\theta_i),\,\hat g_i\rangle - \dfrac{\Ltil\,\eta^2}{2}\|\hat g_i\|^2.
\]
Taking $\E[\,\cdot\mid\theta_i,\beta_i]$ and applying (i) $\langle\nabla_\theta J(\theta_i),m_i\rangle = \frac{1}{2}\big(\|\nabla_\theta J(\theta_i)\|^2 + \|m_i\|^2 - \|m_i - \nabla_\theta J(\theta_i)\|^2\big)$ and (ii) the second-moment decomposition $\E[\|\hat g_i\|^2\mid\theta_i,\beta_i] = \|m_i\|^2 + \hat\sigma_i^2(\beta_i)$, we have
\begin{align*}
\E[J(\theta_{i+1})\mid\theta_i,\beta_i]
&\geq J(\theta_i) + \dfrac{\eta}{2}\|\nabla_\theta J(\theta_i)\|^2 + \dfrac{\eta}{2}(1-\Ltil\eta)\cdot  \|m_i\|^2 - \dfrac{\eta}{2} \|m_i - \nabla_\theta J(\theta_i)\|^2 - \dfrac{\Ltil\eta^2}{2}\hat\sigma_i^2(\beta_i).
\end{align*}

\noindent \textbf{Step 3 (apply the step-size condition and bias bound).} Since $\eta\leq 1/(2\Ltil)$, $1-\Ltil\eta\geq 1/2$, so the $\|m_i\|^2$ term (which is a constant w.r.t. the behavior policy and will not influence our variance) is non-negative and can be dropped from the lower bound. Combining with the bias bound $\|m_i - \nabla_\theta J(\theta_i)\|^2\leq B^2$ from Step 1,
\begin{align}\label{ineq:approx_J}
\E[J(\theta_{i+1})\mid\theta_i,\beta_i] \;\geq\; J(\theta_i) + \dfrac{\eta}{2}\|\nabla_\theta J(\theta_i)\|^2 - \dfrac{\eta B^2}{2} - \dfrac{\Ltil\eta^2}{2}\hat\sigma_i^2(\beta_i).  
\end{align}

\noindent \textbf{Step 4 (tracking decomposition).} The mean--variance relation of $F_i(\beta) = \hat\sigma_i^2(\beta)+\|m_i\|^2$ gives $F_i(\beta) = \hat\sigma_i^2(\beta) + \|m_i\|^2$, and since $\|m_i\|^2$ is independent of $\beta$, we have
\[
\hat\sigma_i^2(\beta_i) \;=\; \hat\sigma_i^2(\beta_i^\star) + \bigl(F_i(\beta_i) - F_i(\beta_i^\star)\bigr).
\]
Substituting it into the bound of (\ref{ineq:approx_J}) and rearranging the terms, we can get
\begin{align*}
\dfrac{\eta}{2}\|\nabla_\theta J(\theta_i)\|^2
&\;\leq\; \E[J(\theta_{i+1}) - J(\theta_i)\mid\theta_i,\beta_i] + \dfrac{\eta B^2}{2} + \dfrac{\Ltil\eta^2}{2}\hat\sigma_i^2(\beta_i^\star) + \dfrac{\Ltil\eta^2}{2}\bigl(F_i(\beta_i) - F_i(\beta_i^\star)\bigr).
\end{align*}

\noindent \textbf{Step 5 (telescoping).} Take total expectation and sum $i=1,\cdots,N$, we have the $J$ summation terms cancel out. Using $\E[J(\theta_{N+1})]\leq J^\star$, the definitions of $\frac{1}{N}\sum_{i=1}^N\E[\hat\sigma_i^2(\beta_i^\star)] = \bar{\hat\sigma}_N^2(\boldsymbol{\beta^\star})$ and $\frac{1}{N}\sum_{i=1}^N\E[F_i(\beta_i) - F_i(\beta_i^\star)] = \varepsilon_{\mathrm{track},N}$, we have
\[
\dfrac{\eta}{2}\sum_{i=1}^N \E\|\nabla_\theta J(\theta_i)\|^2
\;\leq\; J^\star - J(\theta_1) + \dfrac{\eta N B^2}{2} + \dfrac{\Ltil\eta^2 N}{2}\bar{\hat\sigma}_N^2(\boldsymbol{\beta^\star}) + \dfrac{\Ltil\eta^2 N}{2}\varepsilon_{\mathrm{track},N}.
\]
Dividing both sides by $\eta N/2$ yields
\[
\dfrac{1}{N}\sum_{i=1}^N \E\|\nabla_\theta J(\theta_i)\|^2
\;\leq\; \dfrac{2(J^\star - J(\theta_1))}{\eta N} + B^2 + \Ltil\eta\,\bar{\hat\sigma}_N^2(\boldsymbol{\beta^\star}) + \Ltil\eta\,\varepsilon_{\mathrm{track},N},
\]
which is our desired result \eqref{eq:conv-approx-final}.
\end{proof}

\begin{proof}[Proof of Proposition \ref{prop:track}.]
We first state the regularity conditions on the behavior-side optimization. For each iteration $i$ and all $\beta,\beta'\in\mathcal B$, the stage-wise objective $F_i(\beta)$ satisfies:
\begin{itemize}
\item[\textbf{(B1)}] \emph{Convexity and smoothness}: $F_i$ is convex in $\beta$ and $L_\beta$-smooth, i.e., $\|\nabla_\beta F_i(\beta) - \nabla_\beta F_i(\beta')\|\leq L_\beta\|\beta-\beta'\|$.
\item[\textbf{(B2)}] \emph{Quadratic growth}: $F_i(\beta) - F_i(\beta_i^\star) \geq \frac{m_\beta}{2}\|\beta-\beta_i^\star\|^2$ for all $\beta$ and some $m_\beta\le L_\beta$.
\item[\textbf{(B3)}] \emph{Bounded gradient noise}: $\hat d_i$ in~\eqref{eq:bpo-single-grad} is unbiased, $\E[\hat d_i\mid\theta_i,\beta_i]=\nabla_\beta F_i(\beta_i)$, and $\E[\|\hat d_i-\nabla_\beta F_i(\beta_i)\|^2\mid\theta_i,\beta_i]\leq\sigma_\beta^2$.
\item[\textbf{(B4)}] \emph{Lipschitzness of optimal behavior}: the map $\theta\mapsto\beta^\star(\theta)$ satisfies $\|\beta^\star(\theta')-\beta^\star(\theta)\|\le L_\star\|\theta'-\theta\|$ for all $\theta,\theta'$.
\end{itemize}
We adopt the convention $\beta_{N+1}^\star := \beta_N^\star$. Let $V_i := \|\beta_i-\beta_i^\star\|^2$ and $e_i := \E V_i$. We proceed in three steps:

\noindent \textbf{Step 1 (one-step distance contraction).} By expanding the behavior update~\eqref{eq:beta-update}, we get
\begin{align}\label{eq:beta}
\|\beta_{i+1}-\beta_i^\star\|^2 \;=\; V_i \;-\; 2\eta_\beta\langle\hat d_i,\,\beta_i-\beta_i^\star\rangle \;+\; \eta_\beta^2\|\hat d_i\|^2. 
\end{align}
Take $\E[\,\cdot\mid\theta_i,\beta_i]$ and use unbiasedness from \textbf{(B3)} on the cross term, by convexity \textbf{(B1)}, $\langle\nabla_\beta F_i(\beta_i),\beta_i-\beta_i^\star\rangle \geq F_i(\beta_i) - F_i(\beta_i^\star)$. Smoothness \textbf{(B1)} together with $\nabla_\beta F_i(\beta_i^\star)=0$ gives $\|\nabla_\beta F_i(\beta_i)\|^2\leq 2L_\beta(F_i(\beta_i)-F_i(\beta_i^\star))$, so combining with the variance bound in \textbf{(B3)}, we derive
\begin{align}\label{ineq:d_second}
\E[\|\hat d_i\|^2\mid\theta_i,\beta_i] \;\leq\; 2L_\beta(F_i(\beta_i)-F_i(\beta_i^\star)) + \sigma_\beta^2.
\end{align}
By taking (\ref{ineq:d_second}) back to (\ref{eq:beta}), we can get
\[
\E[\|\beta_{i+1}-\beta_i^\star\|^2\mid\theta_i,\beta_i] \;\leq\; V_i \;-\; 2\eta_\beta(1-L_\beta\eta_\beta) \cdot (F_i(\beta_i)-F_i(\beta_i^\star)) \;+\; \eta_\beta^2\sigma_\beta^2.
\]
Since $\eta_\beta\leq 1/(2L_\beta)$, we have $1-L_\beta\eta_\beta\geq 1/2$, and:
\begin{equation}
\E[\|\beta_{i+1}-\beta_i^\star\|^2\mid\theta_i,\beta_i] \;\leq\; V_i \;-\; \eta_\beta(F_i(\beta_i)-F_i(\beta_i^\star)) \;+\; \eta_\beta^2\sigma_\beta^2.
\label{eq:track-onestepA}
\end{equation}
By \textbf{(B2)}, $F_i(\beta_i)-F_i(\beta_i^\star)\geq \frac{m_\beta}{2}V_i$. Splitting $\eta_\beta(F_i-F_i^\star)$ in two equal halves and applying Quadratic growth property to one half,
\[
-\eta_\beta(F_i(\beta_i)-F_i(\beta_i^\star)) \;\leq\; -\frac{\eta_\beta(F_i(\beta_i)-F_i(\beta_i^\star))}{2} \;-\; \frac{\eta_\beta m_\beta}{4}V_i.
\]
Substituting it into~\eqref{eq:track-onestepA}, we get
\begin{equation}
\E[\|\beta_{i+1}-\beta_i^\star\|^2\mid\theta_i,\beta_i] \;\leq\; \left(1-\frac{\eta_\beta m_\beta}{4}\right) \cdot V_i \;-\; \frac{\eta_\beta(F_i(\beta_i)-F_i(\beta_i^\star))}{2} \;+\; \eta_\beta^2\sigma_\beta^2.
\label{eq:track-step1A}
\end{equation}

\noindent \textbf{Step 2 (upper bound $V_i$).} For any $\rho>0$, the elementary inequality gives $\|a+b\|^2\leq(1+\rho) \cdot \|a\|^2+(1+1/\rho) \cdot \|b\|^2$. Taking $a=\beta_{i+1}-\beta_i^\star$ and $b=\beta_i^\star-\beta_{i+1}^\star$ gives
\begin{align}\label{ineq:vi}
V_{i+1} \;\leq\; (1+\rho) \cdot \|\beta_{i+1}-\beta_i^\star\|^2 \;+\; (1+1/\rho) \cdot \|\beta_{i+1}^\star-\beta_i^\star\|^2.
\end{align}
Choose $\rho := \eta_\beta m_\beta/8$. Since $m_\beta\leq L_\beta$ and $\eta_\beta\leq 1/(2L_\beta)$, we have $\rho\leq 1/16$. Hence $1+\rho\leq 9/8$ and $1+1/\rho\leq 9/(\eta_\beta m_\beta)$. Notice that
\[
(1+\rho)\cdot (1-\frac{\eta_\beta m_\beta}{4}) \;=\; 1-\frac{\eta_\beta m_\beta}{8}-\frac{(\eta_\beta m_\beta)^2}{32} \;\leq\; 1-\frac{\eta_\beta m_\beta}{8}.
\]
Multiplying~\eqref{eq:track-step1A} by $(1+\rho)\geq 1$ and dropping the non-positive descent term and taking the results back to (\ref{ineq:vi}),
\begin{equation}
\E[V_{i+1}\mid\theta_i,\beta_i] \;\leq\; (1-\frac{\eta_\beta m_\beta}{8})V_i \;+\; \frac{9}{8}\eta_\beta^2\sigma_\beta^2 \;+\; \frac{9}{\eta_\beta m_\beta}\|\beta_{i+1}^\star-\beta_i^\star\|^2.
\label{eq:track-recursionA}
\end{equation}

\noindent \textbf{Step 3 (telescope).} Take total expectation in~\eqref{eq:track-recursionA} and let $r := 1-\eta_\beta m_\beta/8\in(0,1)$ and $b_i := \frac{9}{8}\eta_\beta^2\sigma_\beta^2 + \frac{9}{\eta_\beta m_\beta}\E\|\beta_{i+1}^\star-\beta_i^\star\|^2$, so $e_{i+1}\leq r\,e_i + b_i$. Summing $i=1,\cdots,N$ and using $\sum_{i=1}^N e_{i+1} = \sum_{i=1}^N e_i + e_{N+1} - e_1$,
\begin{align}\label{telescope_b}
(1-r)\sum_{i=1}^N e_i \;\leq\; e_1 - e_{N+1} + \sum_{i=1}^N b_i \;\leq\; e_1 + \sum_{i=1}^N b_i.
\end{align}
Then, by \textbf{(B4)} and the actor update formula $\theta_{i+1}=\theta_i+\eta\,\hat g_i$,
\[
\|\beta_{i+1}^\star-\beta_i^\star\|^2 \;\leq\; L_\star^2\,\|\theta_{i+1}-\theta_i\|^2 \;=\; L_\star^2\,\eta^2\,\|\hat g_i\|^2.
\]
Under \textbf{(A1)}--\textbf{(A3)} and \textbf{(O3$'$)}, the importance ratio $\pi_{\theta_i}/\bar\mu_{\beta_i,\theta_i}$ is bounded by $1/\varepsilon_{\mathrm{mix}}$ via the coverage mixture~\eqref{eq:def-mixture}; the score is bounded by $G$ via \textbf{(A2)}, and $|\hat Q_i|\leq V_{\max} := r_{\max}/(1-\gamma)+\xi$ from bounded reward and \textbf{(O3$'$)}. Hence
\[
\|\hat g_i\| \;\leq\; \dfrac{1}{1-\gamma}\cdot\dfrac{1}{\varepsilon_{\mathrm{mix}}}\cdot G\cdot V_{\max} \;=:\; M.
\]
Thus $\E\|\beta_{i+1}^\star-\beta_i^\star\|^2 \leq L_\star^2\,\eta^2\,M^2$ and $\sum_{i=1}^N\E\|\beta_{i+1}^\star-\beta_i^\star\|^2\leq N\,L_\star^2\,\eta^2\,M^2$ (by using the convention $\beta_{N+1}^\star:=\beta_N^\star$). Therefore
\[
\sum_{i=1}^N b_i \;\leq\; \frac{9}{8}N\eta_\beta^2\sigma_\beta^2 + \dfrac{9 N L_\star^2 M^2 \eta^2}{\eta_\beta m_\beta}.
\]
Taking the result back to (\ref{telescope_b}) and dividing it by $(1-r)N=(\eta_\beta m_\beta/8)N$,
\[
\dfrac{1}{N}\sum_{i=1}^N e_i \;\leq\; \dfrac{8\,\E V_1}{\eta_\beta m_\beta\, N} \;+\; \dfrac{9\,\eta_\beta\,\sigma_\beta^2}{m_\beta} \;+\; \dfrac{72\,L_\star^2\,M^2\,\eta^2}{\eta_\beta^2 m_\beta^2}.
\]
Finally, by smoothness \textbf{(B1)} and $\nabla_\beta F_i(\beta_i^\star)=0$, we have $F_i(\beta_i)-F_i(\beta_i^\star)\leq \frac{L_\beta}{2}V_i$. Thus
\[
\varepsilon_{\mathrm{track},N} \;\leq\; \dfrac{L_\beta}{2}\cdot\dfrac{1}{N}\sum_{i=1}^N e_i \;\leq\; \dfrac{4 L_\beta\,\E V_1}{\eta_\beta m_\beta\, N} \;+\; \dfrac{9 L_\beta\,\eta_\beta\,\sigma_\beta^2}{2\,m_\beta} \;+\; \dfrac{36\,L_\beta\,L_\star^2\,M^2\,\eta^2}{\eta_\beta^2\,m_\beta^2}.
\]
Hiding the numerical constants and the problem-dependent factors $L_\beta, L_\star, 1/m_\beta, M^2$ inside $\lesssim$ recovers~\eqref{eq:track-bound}.

\end{proof}

\subsection{Discussion of Assumptions \textbf{(B1)}--\textbf{(B4)}.}\label{app:behavior-assumptions} 

We note that Assumptions \textbf{(B1)}--\textbf{(B4)} are sufficient for the explicit tracking rate in Proposition~\ref{prop:track}; they are not required for the closed-form optimal behavior policy or Theorem~\ref{thm:conv-approx}, which leaves the tracking error explicit. Here we discuss how restrictive these assumptions are below:

\noindent \textbf{(B1) Convexity and smoothness.} Smoothness of $F_i(\beta)$ holds whenever $\bar\mu_{\beta,\theta_i}$ is twice continuously differentiable in $\beta$ with bounded first- and second-order log-density derivatives. Since $F_i$ is a composition of these with the bounded importance ratio $\pi/\bar\mu\le 1/\varepsilon_{\mathrm{mix}}$ (from the coverage mixture~\eqref{eq:def-mixture}) and the bounded plug-in $\hat\psi_i$ (from \textbf{(A2)}, \textbf{(O3$'$)}, and bounded reward), smoothness is satisfied by standard parametric families (e.g., Gaussian, softmax). Convexity is more restrictive. For a Gaussian behavior $\mu_\beta(\cdot\mid s) = \mathcal N(\theta_i^\top s, \sigma_\beta^2)$ \emph{without} the coverage mixture, $1/\mu_\beta(a;\sigma_\beta)$ is pointwise convex in $\sigma_\beta$, so $F_i$ is convex in $\sigma_\beta$. With the deployed mixture $\bar\mu_{\beta,\theta_i}$, or for richer parametric families (e.g., deep neural networks), global convexity is a structural assumption rather than a derived property and has to be checked case by case. Extending the analysis to nonconvex $F_i$ via the PL condition alone is a natural direction for future work. \\

\noindent \textbf{(B2) Quadratic growth}. Quadratic growth requires $F_i(\beta) - F_i(\beta_i^\star) \geq \frac{m_\beta}{2}\|\beta-\beta_i^\star\|^2$, i.e., the function value grows at least quadratically away from its minimum. This is strictly weaker than strong convexity, which requires the Hessian to be uniformly positive definite \cite{karimi2016linear}. QG holds automatically near any non-degenerate minimum by Taylor expansion, so the substantive content of \textbf{(B2)} is requiring this quadratic growth to hold uniformly in $\beta$ rather than only locally. For our 1-D experimental setting it can be verified numerically. \\

\textbf{(B3) Unbiased and variance-bounded gradient.} Unbiasedness $\E[\hat d_i\mid\theta_i,\beta_i]=\nabla_\beta F_i(\beta_i)$ holds by construction of the estimator~\eqref{eq:bpo-single-grad}. Bounded conditional variance $\sigma_\beta^2 < \infty$ follows from (i) the coverage mixture bounding the IS ratio $\pi_{\theta_i}/\bar\mu_{\beta_i,\theta_i}$ by $1/\varepsilon_{\mathrm{mix}}$; (ii) the bounded first-order log-density derivative of $\bar\mu_{\beta,\theta_i}$ already required by \textbf{(B1)} smoothness, which yields a uniform bound $\|\nabla_\beta\log\bar\mu_{\beta,\theta_i}\|\leq G_\beta$; and (iii) the bounded plug-in $\hat\psi_i$, which follows from \textbf{(A2)} (score on the actor side, $\|\nabla_\theta\log\pi_{\theta_i}\|\leq G$), \textbf{(O3$'$)}, and bounded reward. Thus no additional structural assumption beyond is needed.

\noindent \textbf{(B4) Lipschitzness of optimal behavior.} Lipschitz is the only assumption tied to the joint $(\theta,\beta)$ structure. Assume cross smoothness holds such that $\|\nabla_\beta F_i(\beta;\theta)-\nabla_\beta F_i(\beta;\theta')\|\le L_{F,\theta}\|\theta-\theta'\|$ for some constant $L_{F,\theta}>0$. Then evaluating $\nabla_\beta F_i$ at $\beta=\beta_i^\star(\theta')$ yields two competing bounds,
$$
\underbrace{\frac{m_\beta}{2}\|\beta_i^\star(\theta')-\beta_i^\star(\theta)\|}_{\text{convex+QG lower bound}} \;\le\; \|\nabla_\beta F_i(\beta_i^\star(\theta');\theta)\| \;\le\; \underbrace{L_{F,\theta}\|\theta-\theta'\|}_{\text{cross-smoothness upper bound}},
$$
which leads to $L_\star\le 2L_{F,\theta}/m_\beta$. We note that this requires a uniform cross-gradient bound involving both the actor and critic. When the critic is learned, the stage-wise behavior optimum can move as either the actor or critic changes, so applying the tracking rate requires controlling both sources of drift.

\subsection{Sampling costs, rollout reuse, and batching}
\label{app:sampling-cost}
\paragraph{Cost units.}
For $T\sim\mathrm{Geom}(1-\gamma)$ on $\{0,1,\cdots\}$, $\E [T]=\gamma/(1-\gamma)$ and $\E[T+1]=1/(1-\gamma)$. Thus $N$ occupancy-state samples require $N\gamma/(1-\gamma)$ expected forward transitions, in addition to $N$ sampled proposal actions and their critic evaluations. The same state-generation cost applies to an on-policy comparator using this sampler. These counts exclude data used to fit a critic and any extra queries for behavior fitting. Consequently, the iteration bounds are oracle bounds, not end-to-end environment-interaction bounds. The sampling budgets, update counts, and query requirements of the additional experiments are described in Appendices~\ref{app:vrpg-comparison} and~\ref{app:pendulum}.

\paragraph{Reusing intermediate transitions.}
Fix the actor during a rollout and write $z_\theta(s,a)=\nabla_\theta\log\pi_\theta(a\mid s)Q^{\pi_\theta}(s,a)$. Retain the on-policy actions $A_t^{\mathrm{env}}$ for $t<T$, and draw a separate terminal action $\widetilde A_T\sim\mu(\cdot\mid S_T)$. An unbiased reuse estimator is
\[
 g_{\mathrm{reuse}}=
 \sum_{t=0}^{T-1}z_\theta(S_t,A_t^{\mathrm{env}})
 +\frac{\pi_\theta(\widetilde A_T\mid S_T)}{\mu(\widetilde A_T\mid S_T)}
 z_\theta(S_T,\widetilde A_T).
\]
Indeed, the prefix and terminal contributions at time $t$ have weights $\mathbb{P}(T>t)=\gamma^{t+1}$ and $\mathbb{P}(T=t)=(1-\gamma)\gamma^t$, whose sum is $\gamma^t$. The policy-gradient identity therefore gives $\E [g_{\mathrm{reuse}}]=\nabla J(\theta)$. This estimator needs critic evaluations at the retained transitions. Temporal correlations remain, so unbiasedness alone does not establish a variance improvement. Continuing trajectories are also useful in practice (Appendix~\ref{app:td-mdp}), but their unweighted state samples need not follow the discounted occupancy distribution.

\paragraph{Batching.}
For $K$ conditionally independent actions drawn from the behavior policy at one sampled state, let $g_K$ average their importance-weighted gradients. With $\operatorname{Var}(X):=\E\|X-\E X\|^2$, the conditional-variance identity gives
\[
 \operatorname{Var}(g_K)=\sigma_{\mathrm{state}}^2+\frac{\sigma_{\mathrm{action}}^2}{K},
 \qquad
 \sigma_{\mathrm{state}}^2=\operatorname{Var}_S(\E[g\mid S]),\quad
 \sigma_{\mathrm{action}}^2=\E_S [\operatorname{Var}(g\mid S)].
\]
This reduces action variance using $K$ local critic queries and one state rollout. Averaging $K$ independent rollout estimators instead divides the full variance by $K$, at $K$ times the rollout cost.

\subsection{The cost of the coverage mixture}
\label{app:coverage-loss}
Fix the actor, critic, and state. Write $\mathcal V_\mu$ for the corresponding second moment and $\bar\mu=(1-\varepsilon)\mu+\varepsilon\pi$. Convexity of $x\mapsto1/x$ gives
\[
 \mathcal V_{\bar\mu}\le (1-\varepsilon)\mathcal V_\mu+\varepsilon\mathcal V_\pi,
 \qquad
 \mathcal V_\pi-\mathcal V_{\bar\mu}
 \ge(1-\varepsilon)(\mathcal V_\pi-\mathcal V_\mu).
\]
The mean gradient does not depend on the behavior policy, so the same statement holds for conditional variance reduction. At $\varepsilon=0.1$, the mixture retains at least $90\%$ of the reduction achieved by an improving behavior policy while bounding $\pi/\bar\mu$ by $10$. 

\subsection{Relaxing the critic accuracy assumption}
\label{app:critic-relaxation}
Uniform action-wise critic accuracy is sufficient but stronger than needed for the actor-bias bound. Conditional on the current actor and critic, define
\[
 \Delta_i=\hat Q_i-Q^{\pi_{\theta_i}},\qquad
 \widetilde\xi_i^2=
 \E_{s\sim d_\rho^{\pi_{\theta_i}},\,a\sim\pi_{\theta_i}}
 \left[\|\nabla_\theta\log\pi_{\theta_i}(a\mid s)\|^2\Delta_i(s,a)^2\right].
\]
If $b_i$ is the critic-induced mean-gradient error and $e_i$ is the difference between the approximate- and exact-critic estimators on the same state-action sample, then
\[
 \|b_i\|^2\le\frac{\widetilde\xi_i^2}{(1-\gamma)^2},
 \qquad
 \E\|e_i\|^2\le\frac{\widetilde\xi_i^2}{\varepsilon_{\mathrm{mix}}(1-\gamma)^2}.
\]
The first bound follows from Jensen's inequality after importance cancellation; the second follows by changing measure to $\pi_{\theta_i}$ and using $\pi_{\theta_i}/\bar\mu_i\le1/\varepsilon_{\mathrm{mix}}$. Keeping the other actor-analysis conditions, the proof of Theorem~\ref{thm:conv-approx} therefore replaces $B^2$ by $N^{-1}\sum_i\E [\widetilde\xi_i^2/(1-\gamma)^2]$. This condition weights action errors by their policy probability and score, rather than requiring a uniform bound on every action. It is still an assumption on critic quality, not a guarantee supplied by TD fitting. In particular, controlling the variance of the behavior gradient requires additional moments of the squared critic and behavior score.

\newpage

\section{Practical Gradient Estimation for AL-BPO}
\label{app:alg-extensions}
This appendix presents two practical implementations of AL-BPO: one using a TD critic to estimate action values in discounted MDPs, and the other using group-relative reward advantages in GRPO for LLM post-training without a critic. We specify the corresponding gradient estimators and actor and behavior-policy updates for each setting.

\subsection{AL-BPO with a TD critic for discounted MDPs}
\label{app:td-mdp}
We keep the actor as the rollout policy and use the behavior policy only for action queries at visited states. We learn an action-value critic $\hat Q_\omega$ by one-step TD and alternate critic fitting with actor and behavior updates.

At iteration $i$, freeze $(\theta_i,\beta_i)$ and copy $\bar\omega_i=\omega_i$. For an actor transition $(s,a^{\mathrm{env}},r,s')$, sample $a'\sim\pi_{\theta_i}(\cdot\mid s')$ if $s'$ is nonterminal and set
\begin{equation}
 G_i^{\mathrm{TD}}=
 \begin{cases}
  r, & \text{if }s'\text{ is terminal},\\
  r+\gamma\hat Q_{\bar\omega_i}(s',a'), & \text{otherwise}.
 \end{cases}
 \label{eq:mdp-td-target}
\end{equation}
A rollout cutoff alone does not count as termination. Store each $(s,a^{\mathrm{env}},G_i^{\mathrm{TD}})$ in $\mathcal D_i$ and fit the critic by minimizing
\begin{equation}
 \mathcal L_i(\omega)=\frac1{|\mathcal D_i|}
 \sum_{(s,a,G)\in\mathcal D_i}\bigl(\hat Q_\omega(s,a)-G\bigr)^2,
 \qquad \hat Q_i=\hat Q_{\omega_{i+1}}.
 \label{eq:mdp-td-loss}
\end{equation}
Keep the targets fixed and differentiate only $\hat Q_\omega(s,a)$. Starting from $\omega_i$, take $K_c$ minibatch gradient steps to obtain $\omega_{i+1}$, then freeze $\hat Q_i$ for the actor and behavior updates.

At a visited state $s$, draw $a^{\mathrm{pg}}\sim\bar\mu_{\beta_i,\theta_i}(\cdot\mid s)$ using~\eqref{eq:def-mixture}. With $w_i=\pi_{\theta_i}/\bar\mu_{\beta_i,\theta_i}$, the local estimates are
\begin{equation}
 \hat g_i(s,a)=w_i(s,a)\nabla_\theta\log\pi_{\theta_i}(a\mid s)\hat Q_i(s,a),\qquad
 \hat d_i(s,a)=-\|\hat g_i(s,a)\|^2\nabla_\beta\log\bar\mu_{\beta_i,\theta_i}(a\mid s).
 \label{eq:mdp-td-updates}
\end{equation}
The squared gradient norm is held fixed when computing the behavior score. These estimates are averaged over rollout states, rather than scaled as independent discounted-occupancy samples.

\begin{algorithm}[htbp]
\caption{AL-BPO for MDPs with a TD critic and continuing actor rollouts}
\label{alg:mdp-td}
\small
\begin{algorithmic}[1]
\Require Initial actor $\theta_1$, behavior $\beta_1$, critic $\omega_1$; $\rho,N,B_c,B_g,K_c,\gamma,\varepsilon_{\mathrm{mix}}$; step sizes $\eta,\eta_\beta,\eta_\omega$.
\State Initialize the rollout state $s\sim\rho$; reset $s\sim\rho$ at episode boundaries throughout the algorithm.
\For{$i=1,2,\cdots,N$}
 \State \textbf{Phase 1 (Critic data collection):}
 Freeze $(\theta_i,\beta_i)$, copy $\bar\omega_i=\omega_i$, and initialize $\mathcal D_i=\varnothing$.
 \For{$j=1,2,\cdots,B_c$}
  \State Execute $a^{\mathrm{env}}\sim\pi_{\theta_i}(\cdot\mid s)$; observe reward $r$ and $s'\sim\mathbb P(\cdot\mid s,a^{\mathrm{env}})$.
  \State If $s'$ is nonterminal, sample $a'\sim\pi_{\theta_i}(\cdot\mid s')$ for the TD target.
  \State Compute $G_{i,j}^{\mathrm{TD}}$ by~\eqref{eq:mdp-td-target}; append $(s,a^{\mathrm{env}},G_{i,j}^{\mathrm{TD}})$ to $\mathcal D_i$.
  \State Advance the rollout to $s\gets s'$ (or reset at an episode boundary).
 \EndFor
 \State \textbf{Phase 2 (TD critic update):}
 Initialize $\omega_{i,1}=\omega_i$; keep $\bar\omega_i$ and all stored TD targets fixed.
 \For{$k=1,2,\cdots,K_c$}
  \State Sample a nonempty minibatch $\mathcal B_{i,k}$ uniformly from $\mathcal D_i$; define $\mathcal L_{i,k}$ by~\eqref{eq:mdp-td-loss} with $\mathcal D_i$ replaced by $\mathcal B_{i,k}$.
  \State Update
  $$
  \omega_{i,k+1}=\omega_{i,k}-\eta_\omega\cdot\nabla_\omega\mathcal L_{i,k}(\omega_{i,k}).
  $$
 \EndFor
 \State Set $\omega_{i+1}=\omega_{i,K_c+1}$ and freeze $\hat Q_i=\hat Q_{\omega_{i+1}}$.
 \State \textbf{Phase 3 (On-policy state collection):}
 Continue the rollout under the frozen actor $\pi_{\theta_i}$.
 \For{$j=1,2,\cdots,B_g$}
  \State Store the current state as $s_j=s$; execute $a^{\mathrm{env}}\sim\pi_{\theta_i}(\cdot\mid s_j)$.
  \State Observe $s'\sim\mathbb P(\cdot\mid s_j,a^{\mathrm{env}})$ and set $s\gets s'$ (or reset at an episode boundary).
 \EndFor
 \State \textbf{Phase 4 (Behavior action queries):}
 \For{$j=1,\cdots,B_g$}
  \State Draw $a_j^{\mathrm{pg}}\sim\bar\mu_{\beta_i,\theta_i}(\cdot\mid s_j)$ without advancing the rollout.
  \State Query $\hat Q_i(s_j,a_j^{\mathrm{pg}})$ and compute $\hat g_{i,j},\hat d_{i,j}$ by~\eqref{eq:mdp-td-updates}.
 \EndFor
 \State \textbf{Phase 5 (Actor and behavior updates):}
 \State Update
    $$
  \theta_{i+1}=\theta_i+\eta\cdot\frac{1}{B_g}\sum_{j=1}^{B_g}\hat g_{i,j},
  \qquad
  \beta_{i+1}=\beta_i-\eta_\beta\cdot\frac{1}{B_g}\sum_{j=1}^{B_g}\hat d_{i,j}.
    $$
\EndFor \\
\Return $\theta_{N+1}$
\end{algorithmic}
\end{algorithm}

\subsection{AL-BPO with GRPO updates}
\label{app:grpo-algorithm}
For each prompt, generate $M\ge2$ responses as in Algorithm~\ref{alg:ext-grpo}: only one token in the first response uses the behavior mixture; all other tokens use the actor. For the completed group $\mathcal Y$, all sampling factors except that token cancel, giving
\begin{equation}
 c_i=\frac{\pi_{\theta_i}(a_i^{\mathrm{pg}}\mid s_\tau)}{\bar\mu_{\beta_i,\theta_i}(a_i^{\mathrm{pg}}\mid s_\tau)}
 =\frac{\mathbb P_i^{\mathrm{actor}}(\mathcal Y\mid x,\tau)}{\mathbb P_i^{\mathrm{AL\text{-}BPO}}(\mathcal Y\mid x,\tau)}.
 \label{eq:ext-grpo-weight}
\end{equation}
Set $c_i=1$ if no intervention occurs. Let $\hat A_{i,j}=(R_j-\bar R_i)/(\sigma_i+\epsilon_A)$ be GRPO's group-normalized reward advantage~\citep{shao2024}, with $\bar R_i,\sigma_i$ the group mean and population standard deviation. For valid response lengths $L_j$ (including EOS), define
\begin{align}
 S_i^{\mathrm{std}}(\theta)&=\frac1M\sum_{j=1}^M\frac1{L_j}\sum_{t=0}^{L_j-1}
 \left[\min\{u_{j,t}\hat A_{i,j},\operatorname{clip}(u_{j,t},1-\epsilon_c,1+\epsilon_c)\hat A_{i,j}\}
 -\lambda_{\mathrm{KL}}\kappa_{j,t}\right],\label{eq:ext-grpo-objective}\\
 u_{j,t}(\theta)&=\frac{\pi_\theta(a_{j,t}\mid s_{j,t})}{\pi_{\theta_i}(a_{j,t}\mid s_{j,t})},\quad
 \kappa_{j,t}=q_{j,t}-\log q_{j,t}-1,\quad
 q_{j,t}(\theta)=\frac{\pi_{\mathrm{ref}}(a_{j,t}\mid s_{j,t})}{\pi_\theta(a_{j,t}\mid s_{j,t})}.\nonumber
\end{align}
The corrected objective is $S_i=c_i S_i^{\mathrm{std}}$, including its KL term. Hold $c_i$, advantages, lengths, the old actor, and reference fixed during actor differentiation; keep $c_i$ outside clipping. The updates use
\begin{equation}
 \hat g_i=c_i\nabla_\theta S_i^{\mathrm{std}}(\theta_i),\qquad
 \hat d_i=-\|\hat g_i\|^2\nabla_\beta\log\bar\mu_{\beta_i,\theta_i}(a_i^{\mathrm{pg}}\mid s_\tau),
 \label{eq:ext-grpo-gradients}
\end{equation}
with $\hat d_i=0$ if no intervention occurs. Importance correction preserves the expected standard-GRPO surrogate gradient. Differentiating its second moment gives $\hat d_i$: the sampling density contributes one behavior score, and the squared weight contributes minus twice that score. All valid tokens enter the loss, so there is no factor $H$. Note that setting $\varepsilon_{\mathrm{mix}}=1$ just recovers the standard GRPO.

\begin{algorithm}[htbp]
\caption{AL-BPO with GRPO: one intervention per response group}
\label{alg:ext-grpo}
\small
\begin{algorithmic}[1]
\Require Initial SFT actor $\theta_1$, behavior $\beta_1$, fixed $\pi_{\mathrm{ref}}$; $\rho,H,N,M,\varepsilon_{\mathrm{mix}},\epsilon_A,\epsilon_c,\lambda_{\mathrm{KL}}$; step sizes $\eta,\eta_\beta$.
\For{$i=1,2,\cdots,N$}
 \State Freeze $(\theta_i,\beta_i)$ during Phases 1--4; keep $\pi_{\mathrm{ref}}$ fixed throughout training.
 \State \textbf{Phase 1 (State sampling):}
 Draw a prompt $x\sim\rho$ and independent $\tau\sim\mathrm{Uniform}\{0,\cdots,H-1\}$.
 \State Generate the first $\tau$ tokens under $\pi_{\theta_i}$ to obtain $s_\tau$; stop at EOS and treat subsequent states as absorbing.
 \State \textbf{Phase 2 (AL-BPO action sampling and response completion):}
 \If{$s_\tau$ is absorbing}
  \State Retain the completed actor response as $y^{(1)}$; set $c_i=1$.
 \Else
  \State Draw $a_i^{\mathrm{pg}}\sim\bar\mu_{\beta_i,\theta_i}(\cdot\mid s_\tau)$ using~\eqref{eq:def-mixture} and append it to the prefix.
  \State Complete $y^{(1)}$ under $\pi_{\theta_i}$ until EOS or total response length $H$; compute $c_i$ by~\eqref{eq:ext-grpo-weight}.
 \EndIf
 \State Generate $y^{(2)},\cdots,y^{(M)}$ independently from the same prompt $x$ under $\pi_{\theta_i}$, each until EOS or $H$ tokens.
 \State \textbf{Phase 3 (Group objective):}
 Evaluate $R_j=R(x,y^{(j)})$ for each $j=1,\cdots,M$; record valid lengths $L_j$ and token pairs $(s_{j,t},a_{j,t})$.
 \State Compute the group-normalized advantages $\hat A_{i,j}$ from the rewards as defined above.
 \State Form the surrogate in~\eqref{eq:ext-grpo-objective} over all valid response tokens; multiply the entire objective, including the KL term, by $c_i$.
 \State \textbf{Phase 4 (Gradient estimation):}
 Compute $\hat g_i$ by~\eqref{eq:ext-grpo-gradients}, holding $c_i$, advantages, lengths, the old actor, and reference fixed.
 \If{no intervention occurred or $\varepsilon_{\mathrm{mix}}=1$}
  \State Set $\hat d_i=0$.
 \Else
  \State Compute $\hat d_i$ by~\eqref{eq:ext-grpo-gradients}, holding the whole-group norm $\|\hat g_i\|^2$ fixed.
 \EndIf
 \State \textbf{Phase 5 (Actor and behavior updates):}
 \State Update
    $$
  \theta_{i+1}=\theta_i+\eta\cdot\hat g_i,
  \qquad
  \beta_{i+1}=\beta_i-\eta_\beta\cdot\hat d_i.
    $$
\EndFor \\
\Return $\theta_{N+1}$
\end{algorithmic}
\end{algorithm}
\quad \\
\clearpage
\newpage

\section{Experiment Details for Synthetic and Continuous-Control Benchmarks}\label{app:exp}

All experiments for synthetic environments were run on a local laptop with an Apple M2 chip and 8GB of memory. Each experiment took less than 10 minutes to complete.
 
\subsection{Environments and closed-form gradients}

\paragraph{Contextual bandit ($\gamma = 0$).}
State $s \sim \mathcal{N}(0, I_d)$ with $d = 4$, action $a \in \mathbb{R}$,
and reward $r(s, a) = -\frac{1}{4}(a - w^{\top} s)^{4}$ with
$w \sim \mathcal{N}(0, I_d / d)$ drawn at the beginning of the experiment and held fixed across all random seeds. The optimal policy is $\theta^{\star} = (0, w)$ with
$J^{\star} = -\frac{3}{4}$.\footnote{We introduce an intercept term as does in standard contextual bandit literature.} Under the Gaussian policy
$\pi_\theta(a \mid s) = \mathcal{N}(\theta_0 + \theta_1^{\top} s, 1)$,
$u := a - w^{\top} s$ is Gaussian with mean $\theta_0$ and variance
$\|\theta_1 - w\|^2 + 1$, giving
\[
J(\theta) = -\frac{1}{4}(\mu_u^4 + 6 \mu_u^2 \nu_u + 3 \nu_u^2),
\qquad
\mu_u = \theta_0,\; \nu_u = \|\theta_1 - w\|^2 + 1,
\]
and a closed-form $\nabla J$ can be calculated exactly by the chain rule. We use this exact
gradient to evaluate the optimality gap $\|\nabla J(\theta_i)\|^2$ for every 50 iterations.

\paragraph{Multi-step MDP ($\gamma > 0$).} State $s_t \in \mathbb{R}^d$ with $d = 4$, $s_0 \sim \mathcal{N}(0, I_d)$, linear-Gaussian dynamics $s_{t+1} = A s_t + \varepsilon_t$ with $A \in \mathbb{R}^{d \times d}$ a randomly sampled matrix of spectral radius $0.9$ and $\varepsilon_t \sim \mathcal{N}(0, \sigma_\varepsilon^2 I_d)$ with $\sigma_\varepsilon = 0.5$. The per-step reward is the same quartic $r(s, a) = -\frac{1}{4}(a - w^{\top} s)^4$, and the horizon is infinite. %

For this MDP, $J(\theta)$ admits a closed form because conditioned on $s_t$, $u_t$ (defined before) is Gaussian and the discounted state covariance $\Sigma_t = \mathbb{E}[s_t s_t^{\top}]$ obeys the recursion of $\Sigma_{t+1} = A \Sigma_t A^{\top} + \sigma_\varepsilon^2 I_d$ and we can conclude:
$$
J(\theta) \;=\; -\frac{1}{4} \sum_{t \ge 0} \gamma^t
\bigl( \mu_u^4 + 6 \mu_u^2 \nu_u^{(t)} + 3 (\nu_u^{(t)})^2 \bigr),
\qquad
\nu_u^{(t)} = (\theta_1 - w)^{\top} \Sigma_t (\theta_1 - w) + 1.
$$
We truncate the total reward summation at $t = 200$ and use this as the optimality-gap reference, identical in role to the bandit case.

\subsection{Algorithm and implementation details}

All four behaviors \textbf{B1}--\textbf{B4} share the actor update and the deployed mixture $\bar\mu_{\beta,\theta} = (1 - \varepsilon_{\mathrm{mix}})\cdot \mu_\beta +
\varepsilon_{\mathrm{mix}}\cdot \pi_\theta$ from \eqref{eq:def-mixture} with $\varepsilon_{\mathrm{mix}} = 0.1$. For \textbf{B4}, the behavior policy is $\mu_\beta(\cdot \mid s) = \mathcal{N}(\theta^{\top} s, \exp(2 \log \sigma_\beta))$ and only the scalar $\log \sigma_\beta$ is updated, by the single-sample behavior gradient~\eqref{eq:bpo-single-grad}.

\paragraph{Critic (for $\gamma > 0$ only).} We construct the estimator of the value function through $\hat V_{\omega}(s) = \omega^{\top} \phi(s)$ on quadratic features $\phi(s) = (1, s, \mathrm{vec}(s s^{\top})) \in \mathbb{R}^{1 + d + d^2}$, fit (the linear coefficient $\omega$) by ridge regression (with penalty coefficient $10^{-3}$) on $300$ Monte Carlo on-policy returns, and re-fit for every $400$ actor iterations. %

\paragraph{Stability guarantees.} We clip the actor gradient norm at $200$ (for $\gamma=0$) or $500$ (for $\gamma=0.9$), the behavior gradient $\rho^2 \cdot \psi$ at $10^3$, and clamp $\log \sigma_\beta$ to
$[-1.5, 1.5]$. Note that the experiments show that AL-BPO does not hit these boundaries in its steady state.

\paragraph{Hyperparameters.}
Table~\ref{tab:hyper} lists the actor and behavior step sizes used in each
setting. The step sizes for $\gamma=0.9$ are $30\times$ smaller than those for $\gamma=0$ to compensate the $1 / (1 - \gamma) = 10$ factor in the policy gradient estimator. Each experiment is repeated over $20$ seeds.
\begin{table}[htbp]
\centering
\small
\caption{Hyperparameters for the experiments in Figure \ref{fig:bpo-quartic}}
\label{tab:hyper}
\begin{tabular}{lccccc}
\toprule
Setting & $N$ & $\eta$ (actor) & $\eta_\beta$ (behavior) &
$\varepsilon_{\mathrm{mix}}$ & seeds \\
\midrule
Bandit ($\gamma = 0$)   & $10000$ & $10^{-3}$            & $4 \times 10^{-3}$    & $0.1$ & $20$ \\
MDP ($\gamma = 0.9$)    & $20000$ & $3 \times 10^{-5}$   & $1.2 \times 10^{-4}$  & $0.1$ & $20$ \\
\bottomrule
\end{tabular}
\end{table}

\paragraph{Omitted details in the figures.} In Figure~\ref{fig:bpo-quartic}(a) plot $\|\hat g_i\|^2$ as a proxy for the per-step estimator second moment. Because $\hat g$ is heavy-tailed (its per-step standard deviation is roughly twice its mean in our settings), a single-sample snapshot every 50 iterations would give a misleadingly noisy trace. We therefore record the running average of $\|\hat g\|^2$ over each 50-iteration window. For display, we additionally smooth across seeds with a window of 10 logged points, plot the median and shade the $25$--$75\%$ percentile band.

\subsection{Supplementary experiments}

\paragraph{Different reward functions.} We extend the bandit setting with reward $r(s, a) = -|a - w^{\top} s|^p / p$ for $p \in \{2, 4, 6\}$ (so $p = 4$ recovers the quartic setting in Figure \ref{fig:bpo-quartic}). Hyperparameters are tuned per $p$ to keep updates well-scaled: actor step
sizes $(\eta_2, \eta_4, \eta_6) = (3 \times 10^{-3}, 10^{-3}, 2 \times 10^{-4})$, with $\eta_\beta = 4 \eta$. We compare on-policy
\textbf{(B1)} against AL-BPO \textbf{(B4)} over $20$ seeds. 

\begin{figure}[htbp]
  \centering
  \includegraphics[width=\textwidth]{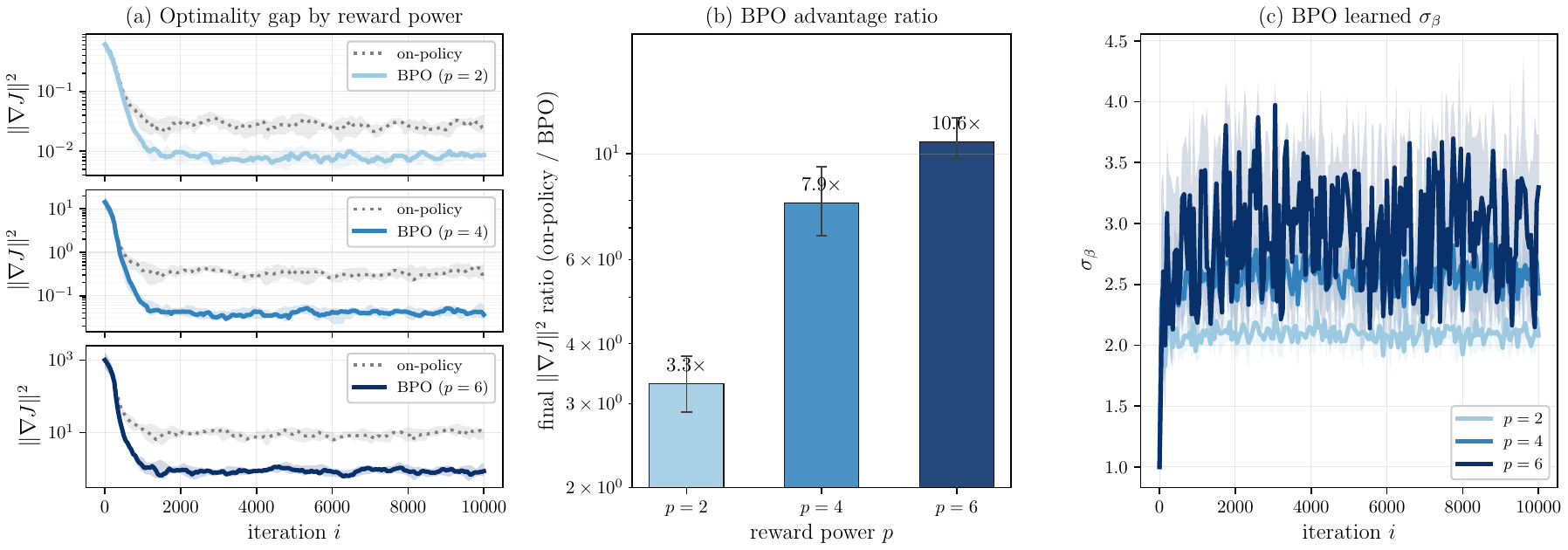}
  \caption{%
  AL-BPO advantage in the contextual bandit setting as a function of reward power $p\in\{2,4,6\}$.
  }
  \label{fig:bpo-reward-sweep}
\end{figure}

Figure~\ref{fig:bpo-reward-sweep} shows AL-BPO's advantage, measured as the ratio of the on-policy final $\|\nabla J\|^2$ to the AL-BPO final $\|\nabla J\|^2$, which grows monotonically with $p$: $3.3\times$ at $p = 2$, $7.9\times$ at $p = 4$, and $10.6\times$ at $p = 6$. The learned $\sigma_\beta$ also increases with $p$ (from $\approx 2.1$ to $\approx 3.0$), consistent with the prediction that heavy-tailed rewards requires wider behavior support to control $\rho^2 \psi$.

\begin{figure}[htbp]
  \centering
  \includegraphics[width=\textwidth]{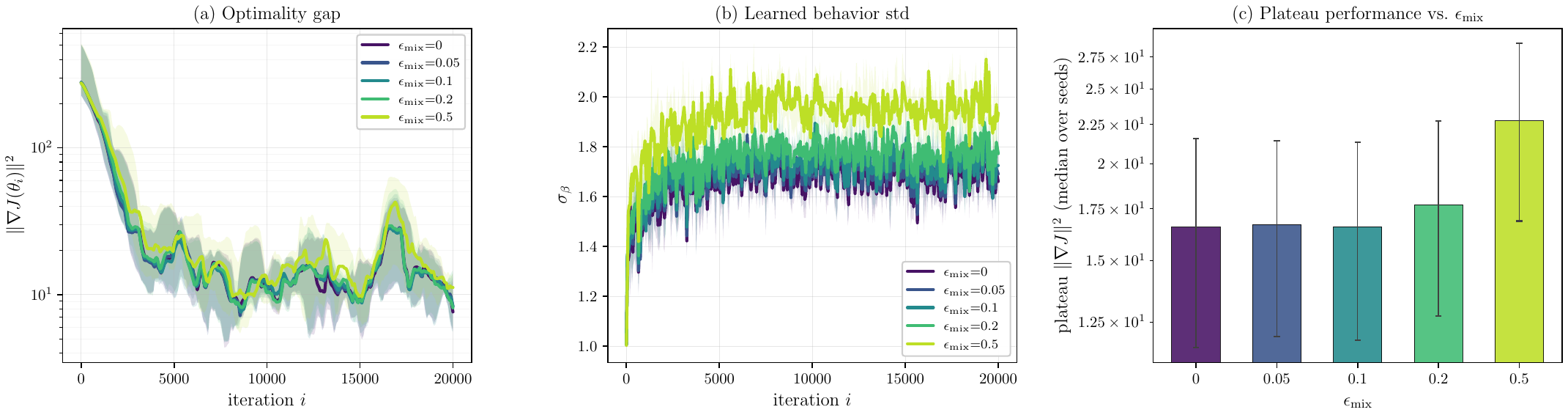}
  \caption{%
   Ablation over the coverage mixture weight $\varepsilon_{\mathrm{mix}}\in\{0,0.05,0.1,0.2,0.5\}$ for \textbf{B4} in Environment~(ii) with $10$ seeds.
  }
  \label{fig:bpo-eps-mix}
\end{figure}

\paragraph{Different mixture parameters.} Holding all other components of B4 fixed in the Environment (ii) ($\gamma=0.9$ setting), we vary $\varepsilon_{\mathrm{mix}} \in \{0, 0.05, 0.1, 0.2, 0.5\}$ over $10$ seeds. Figure~\ref{fig:bpo-eps-mix} shows the final $\|\nabla J\|^2$ is essentially constant ($\approx 11$--$13$) for $\varepsilon_{\mathrm{mix}} \in [0, 0.2]$
and only degrades to $\approx 16$ at $\varepsilon_{\mathrm{mix}} = 0.5$.
Notably, the $\varepsilon_{\mathrm{mix}} = 0$ case, where the
finite-variance proof technically does not apply, did not diverge in any
of the $10$ seeds. By gradient clipping and BPO's tendency to learn a moderate $\sigma_\beta$ provide enough stability in practice. The learned $\sigma_\beta$ shifts upward with $\varepsilon_{\mathrm{mix}}$, as the on-policy part in the mixture biases the single sample behavior gradient toward larger $\sigma_\beta$.

\subsection{Comparison with recursive variance reduction}
\label{app:vrpg-comparison}
\paragraph{Scope and rates.}
SVRPG~\citep{papini2018svrpg} and SRVR-PG~\citep{xu2020srvrpg} reduce estimation error across updates, whereas AL-BPO optimizes action sampling within an update. For an averaged expected squared gradient norm at most $\delta$, our exact-oracle bound gives $O(\delta^{-2})$ occupancy samples; SRVR-PG gives $O(\delta^{-3/2})$ trajectories under its assumptions. AL-BPO improves the variance constant, not this worst-case exponent. A trajectory costs multiple transitions, while our estimator also requires a local critic query. Different horizons, oracle assumptions, and hidden constants preclude an end-to-end efficiency ranking from these rates alone.

\paragraph{Controlled comparison.}
We use the quartic, action-independent MDP of Environment~(ii), with $d=4$, $\gamma=0.9$, and the same local critic for all methods, evaluated from the linear-Gaussian model with a $200$-step future sum. Unlike the fitted-critic experiment in Section~\ref{sec:synthetic-study}, this comparison isolates gradient estimation. Analytic returns and gradients use a $240$-step sum. Geometric state rollouts are capped at $256$ steps. Hyperparameters were selected using pilot seeds $0$--$4$ and then frozen for $20$ seeds $100$--$119$. All methods use actor step size $0.0003$ and a budget cap of $20000$ state samples. Ordinary updates use batches of $8$; recursive methods use a snapshot batch of $128$, followed by $16$ inner updates with batches of $8$. AL-BPO uses behavior step size $0.001$ and coverage $0.1$. Actor and behavior gradients are clipped at norm $500$, the behavior objective's sample contribution at $10000$, and the behavior log standard deviation to $[-1.5,1.5]$.

For the combination, action-independent dynamics make $d_\rho^{\pi_\theta}$ independent of $\theta$. Let $G_\theta^\mu(s,a)$ denote the gradient estimator formed from this local critic with denominator $\mu(a\mid s)$. Between snapshot refreshes, use
\[
 v_t=v_{t-1}+\frac1b\sum_{j=1}^b
 \left[G_{\theta_t}^{\bar\mu_t}(s_j,a_j)-G_{\theta_{t-1}}^{\bar\mu_t}(s_j,a_j)\right],
 \qquad a_j\sim\bar\mu_t(\cdot\mid s_j).
\]
Both terms use the current sampling denominator. This is a controlled combination for action-independent transitions, not a general-MDP convergence result.

\begin{table}[htbp]
\centering\small
\caption{Controlled comparison. Each entry is the median across seeds. Direction error is the squared error of the unclipped update estimator relative to the analytic gradient.}
\label{tab:vrpg-results}
\begin{tabular}{lrrr}\toprule
Method & $\|\nabla J\|^2$ & $J^\star-J$ & Direction error\\\midrule
On-policy &30.20&0.4905&7458.2\\
AL-BPO &11.96&0.1950&3293.1\\
SVRPG &34.67&0.5646&508.5\\
SRVR-PG &37.70&0.6155&395.4\\
AL-BPO + SRVR-PG &11.70&0.2059&168.5\\\bottomrule
\end{tabular}
\end{table}
Relative to SRVR-PG, the combined method has paired median ratios of $0.415$ [$0.391,0.478$] for direction error and $0.336$ [$0.266,0.495$] for return gap ($95\%$ percentile intervals from $20000$ paired-seed bootstrap resamples). These support complementarity in this setting. Its return-gap ratio relative to AL-BPO alone is $1.077$ [$0.768,1.321$], so a further optimization improvement is not resolved. AL-BPO alone also has larger direction error than the recursive methods; lower error and faster optimization need not rank methods identically.

Within the $20000$-state budget cap, on-policy PG and AL-BPO perform $2500$ actor updates, while the snapshot and recursive batches allow $1326$ updates for SVRPG, SRVR-PG, and AL-BPO + SRVR-PG. Each recursive inner sample requires critic evaluations at both the current and reference policies, whereas an ordinary sample requires one. These analytic critic queries require no additional simulator transitions or critic fitting.

\subsection{Coverage, family restriction, and behavior optimization}
\label{app:proposal-diagnostic}
This experiment examines the gap between the optimal behavior policy and the behavior policy learned by AL-BPO. With the actor fixed, we compare the effects of the coverage mixture, the restriction to a Gaussian behavior-policy family, and behavior optimization on the gradient estimator's second moment.

We fix a Gaussian actor and $256$ Gaussian contexts in the four-dimensional quartic bandit, and evaluate the action integrals by $64$-point Gauss--Hermite quadrature. The actor has unit standard deviation; the fixed problem uses seed $42$, with $w\sim\mathcal N(0,I_4)/2$ and actor parameters drawn from $\mathcal N(0,0.25^2I_5)$. The behavior family is Gaussian, centered at the actor mean, with one shared log standard deviation. Its reference optimum is obtained by a grid search followed by golden-section refinement. Table~\ref{tab:proposal-loss} normalizes the on-policy second moment to one and uses coverage $0.1$. The learned behavior policy uses $2000$ single-sample updates at step size $0.004$ over $20$ seeds ($0$--$19$), with scalar gradient clipping at $200$ and log standard-deviation ratio constrained to $[-2,2]$.
\begin{table}[htbp]
\centering
\small
\caption{Comparison of behavior policies with a fixed actor. The covered oracle is the mixture of the unconstrained oracle with the actor. The learned entry is the median over seeds.}
\label{tab:proposal-loss}
\begin{tabular}{lr}\toprule
Behavior policy & Normalized second moment\\\midrule
On-policy &1.000000\\
Unconstrained oracle &0.089479\\
Covered oracle &0.094058\\
Best covered Gaussian &0.265677\\
Learned covered Gaussian &0.265926\\\bottomrule
\end{tabular}
\end{table}

The successive costs are $0.004579$ for mixing the oracle, $0.171619$ between that reference and the best covered Gaussian, and $0.000249$ for the final optimization residual. The learned behavior policy reduces the on-policy second moment by $73.4\%$, with its interquartile range $[0.265762,0.266770]$. We can see that family restriction dominates in this example. 

\subsection{Continuous control on Pendulum-v1}
\label{app:pendulum}
\paragraph{Setup.}
We further evaluate AL-BPO on Pendulum-v1 with neural actor, value, action-value, and behavior networks, each using two hidden layers of $64$ tanh units. The actor is a tanh-squashed Gaussian with a learned log standard deviation. We compare an A2C-style baseline using observed actions and GAE advantages, an on-policy action-query control (OnPolicy-Q), and AL-BPO. All methods collect $100000$ online transitions under the actor and perform $1563$ actor updates and $7815$ critic updates. The query-based methods draw one additional, unexecuted action per collected state for gradient estimation; only its distribution differs between OnPolicy-Q and AL-BPO.

\paragraph{Approximate critic and training.}
These sampled actions are evaluated by $10$ transitions of the public Pendulum dynamics, followed by a learned terminal value. After the queried first action, the rollout uses the actor's mean action. We note that this is a model-rollout approximate critic. The learned value and action-value networks fit GAE-derived bootstrapped returns, with $\gamma=0.99$, $\lambda=0.95$, and reward scale $0.1$. Rollout batches contain $64$ transitions; critic fitting uses five epochs and minibatches of $64$. Adam learning rates for actor, critic, and behavior are $0.0003$, $0.001$, and $0.001$. The query-based updates use importance-weighted advantages obtained by subtracting the learned value from the model-rollout estimate. Their centering and scaling statistics are computed from queries at the collected actor actions. The entropy coefficient is $0.001$. AL-BPO takes one behavior update per batch using $8$ states and $7$-node quadrature, with coverage $0.1$.

\paragraph{Evaluation and results.}
We use all ten prespecified seeds $200$--$209$. Evaluation occurs about every $5000$ online transitions; the final return averages five deterministic episodes at the final checkpoint. Intervals use $100000$ percentile bootstrap resamples of seed statistics. Table~\ref{tab:pendulum-results} reports final returns. AL-BPO improves return over the A2C-style baseline by $120.3$ [$61.7,185.3$], while the paired difference from OnPolicy-Q is $5.2$ [$-23.8,38.8$]. At common states with the same actor and critic, the conditional second-moment ratio of AL-BPO to on-policy action sampling is $0.747$ [$0.720,0.776$], a $25.3\%$ reduction. Thus the experiment supports action-level second-moment reduction with neural networks.

\begin{table}[htbp]
\centering
\small
\caption{Pendulum-v1 results over ten seeds. Returns are means with $95\%$ seed-bootstrap intervals. All methods use $100000$ online training transitions and $1563$ actor updates.}
\label{tab:pendulum-results}
\begin{tabular}{lr}\toprule
Method & Final return [95\% CI]\\\midrule
A2C-style & $-1091.2\;[-1122.1,-1060.9]$\\
OnPolicy-Q & $-976.1\;[-1021.2,-933.4]$\\
AL-BPO & $-970.9\;[-1028.1,-913.4]$\\\bottomrule
\end{tabular}
\end{table}

\newpage
\section{Experiment Details for LLM Post-Training}\label{app:rf}

\paragraph{Task and data.}
We study one-shot antenna design: a prompt specifies the frequency band, impedance match, and board requirements, and the model returns a complete printed circuit board (PCB) geometry. The prompts cover monopole, patch, MIFA, and meander-line antennas with target frequencies from $1$ to $20$ GHz. Each prompt is derived from a reference design, with RF criteria reviewed by RF engineers. We use $6185$ training examples and $500$ validation examples for SFT, and $4560$ training examples and $501$ validation examples for RL. No reference design is shared across these four splits.

\paragraph{Training reward.}
Heaviside predicts electromagnetic performance from the generated geometry~\citep{bryant2026rfstudio}. A design receives zero reward if the PCB is invalid, does not match the requested board, or has no resonance reaching $-10$ dB within $5\%$ of the target frequency. Otherwise, the reward averages clipped piecewise-linear scores for resonance, bandwidth, realized gain, and total efficiency. These predictions supply the training reward, and the validation results below are computed with Palace.

\paragraph{Post-training setup.}
We fine-tune Qwen3-4B-Instruct with a rank-$16$ LoRA adapter, containing approximately $33$M trainable parameters. SFT runs for $40$ epochs. RL starts from the merged epoch-$31$ SFT checkpoint with a fresh rank-$16$ adapter and uses GRPO with AL-BPO. Each of the $500$ RL updates uses $32$ prompts and $16$ responses per prompt, giving $512$ responses per update and about $3.5$ passes through the RL training set. Table~\ref{tab:rf-config} lists the training settings.

\begin{table}[!htbp]
  \centering
  \small
    \caption{Training settings for the RF antenna design experiment.}
  \label{tab:rf-config}
  \begin{tabular}{@{}ll@{}}
    \toprule
    Setting & Value \\
    \midrule
    LoRA rank / trainable parameters & $16$ / approximately $33$M \\
    SFT epochs / checkpoint used to initialize RL & $40$ / epoch $31$ \\
    RL updates / prompts per update & $500$ / $32$ \\
    Responses per prompt / per update & $16$ / $512$ \\
    Actor learning rate / sampling temperature & $10^{-6}$ / $1$ \\
    Maximum response length & $4096$ tokens \\
    KL penalty coefficient & $10^{-3}$ \\
    Behavior top-$k$ / actor mixture weight & $20$ / $\varepsilon_{\mathrm{mix}}=1/2$ \\
    Prefix-selection probability threshold & $0.99$ \\
    Behavior updates per batch & $1$ \\
    Training / rollout framework & FSDP / vLLM \\
    Hardware & $16\times$ NVIDIA A10G GPUs \\
    Reported training compute & $1044$ GPU-hours \\
    \bottomrule
  \end{tabular}
\end{table}

\paragraph{AL-BPO implementation.}
Within each group of $16$ responses, only one token in one response is sampled from the behavior mixture. Starting from a random position, we choose the first prefix where the actor's largest next-token probability is below $0.99$. The behavior policy $\mu_\beta$ is the actor's top-$20$ distribution at temperature $e^\beta$, mixed equally with the actor. All other tokens are sampled from the actor. Since the prefix-selection rule depends only on the actor, the group correction is the single-token ratio in~\eqref{eq:ext-grpo-weight}, bounded by $2$. We apply this weight to the group objective and take one behavior-parameter update per batch using the squared group-gradient norm, as in Algorithm~\ref{alg:ext-grpo}.

\paragraph{Evaluation.}
We compare the base model, the SFT model, and SFT + AL-BPO (the SFT model after GRPO post-training with AL-BPO). Of the $501$ held-out RL validation prompts, $470$ have simulation evidence for all three policies; every reported metric uses this common subset. Palace full-wave simulations provide the electromagnetic quantities used to compute validation rewards. Invalid designs receive zero reward. A design counts as successful if it meets the requested RF criteria, except that total efficiency may be up to $15$ percentage points below the requested target. We also report the fraction of designs with reward above $0.5$. The $95\%$ intervals in Table~\ref{tab:rf-results} are obtained by bootstrapping validation prompts which describe uncertainty across prompts. The zero-width interval for base-model success reflects zero observed successes in this sample.

\begin{figure}[htbp]
  \centering
    \includegraphics[width=\linewidth,height=0.80\textheight,keepaspectratio]{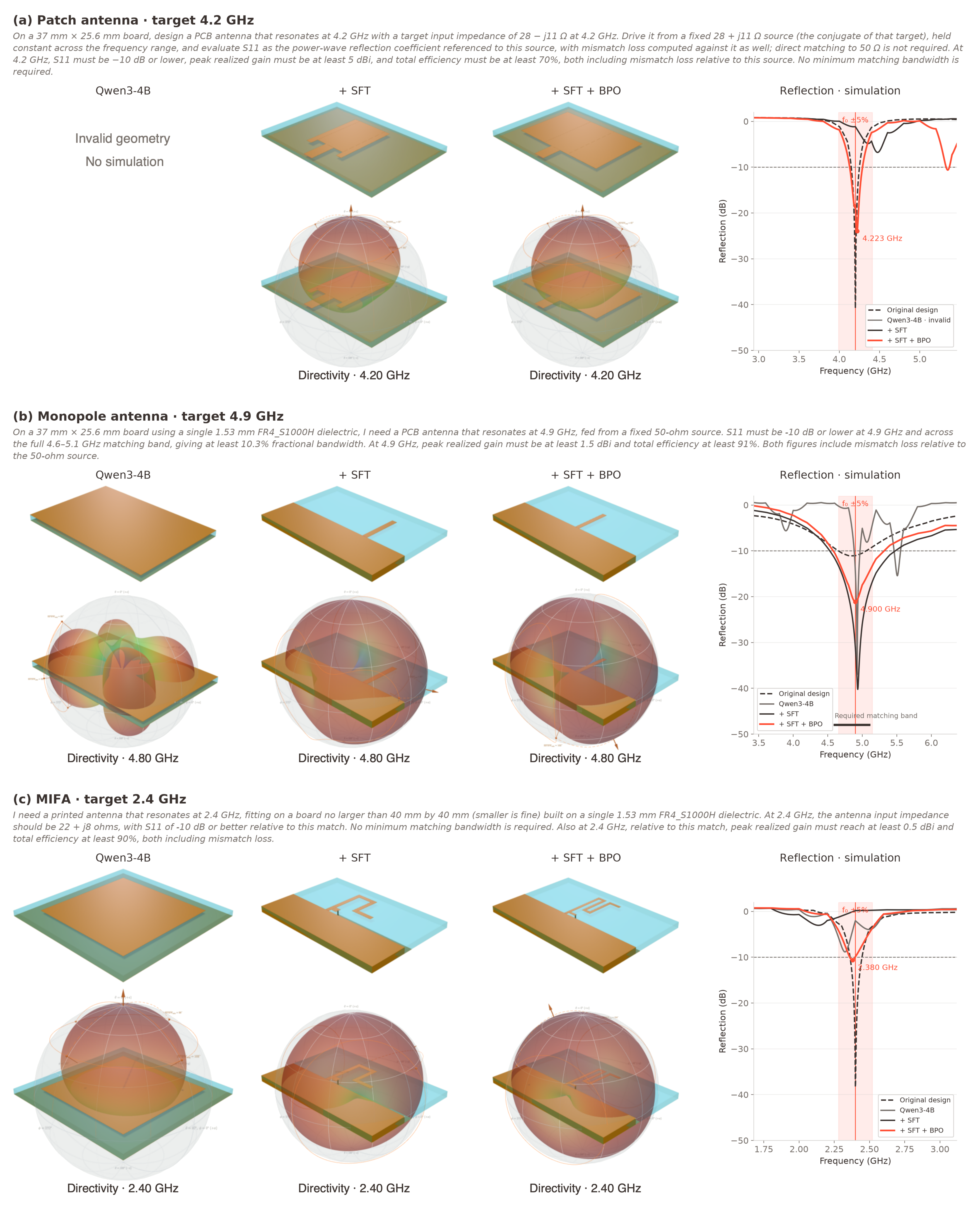}
  \caption{Three selected RF validation examples: (a) patch antenna, (b) monopole antenna, and (c) MIFA. Columns show the base, SFT, and post-trained designs, followed by Palace-simulated reflection curves. Reflection is referenced to the source specified in each prompt; directivity is shown at the frequency labeled below each board. Shaded bands mark $\pm5\%$ of the target frequency, and the horizontal dashed line marks $-10$ dB.}
  \label{fig:rf-gallery}
\end{figure}

\paragraph{Results.} Figure~\ref{fig:rf-gallery} shows three selected validation prompts and the designs generated by each policy, together with their Palace-simulated reflection responses. In the patch and MIFA examples, the post-trained designs reach $-10$\,dB within the target frequency window, whereas the SFT designs do not. These examples illustrate the changes in geometry and resonance. The aggregate results are reported in Table~\ref{tab:rf-results} in the main context, which demonstrate the application of AL-BPO to GRPO-based LLM post-training and report the gains of the combined procedure over SFT.

\end{document}